\def\cleanversion{1}
\documentclass[10pt,letterpaper]{article}

\usepackage[hmargin=1.3in,vmargin=1in]{geometry}
\usepackage{mathpazo}
\usepackage[numbers,square,sort&compress]{natbib}
\usepackage{multibib,etoolbox}
\newcites{app}{Appendix References}
\usepackage[font=small,labelfont=bf]{caption}
\usepackage{microtype,graphicx,booktabs}
\usepackage{wrapfig,tikz}
\usepackage{xurl,float}
\usepackage[colorlinks=true,linkcolor=blue,citecolor=blue,urlcolor=blue]{hyperref}
\usepackage{amsmath,amssymb,mathtools,xcolor,array,longtable}
\usepackage[capitalize,noabbrev]{cleveref}

\graphicspath{{figures/}}

\newif\ifagentmarkup
\ifdefined\cleanversion\agentmarkupfalse\else\agentmarkuptrue\fi
\ifagentmarkup

\newcommand{\owen}[1]{{\color{teal} [Owen: {#1}]}}
\definecolor{blogcolor}{RGB}{0,145,160}

\else

\newcommand{\owen}[1]{}

\fi

\newcommand{\xhdr}[1]{\noindent\textbf{#1.}}

\title{\textbf{The Shelf Life of LLM Findings}}
\author{\textbf{Owen Queen \qquad James Zou}\\[0.5em]Stanford University}
\date{}

\begin{document}
\maketitle

\begin{abstract}
Published findings about large language models (LLMs) shape research, deployment decisions, and public perception about LLM capabilities.
Empirical LLM research has often focused on characterizing specific failure modes to track capabilities, risks, and biases, but these studies rarely follow up on such claims as new model generations are released.
In this work, we present a longitudinal re-evaluation of 50 findings across 20 models from eight developers, released between July 2024 and September 2026.
We implement paper-specific tests, check reproduction against original results, and measure how much of each reference effect remains across model releases.
We standardize the re-evaluation of empirical claims about LLMs across a variety of claim types, allowing us to map their persistence over successive model releases.
Of the 50 findings, 22 (44\%) have expired, 17 (34\%) have weakened, eight (16\%) persist, and three (6\%) have strengthened.
All nine reasoning findings have expired or weakened, whereas persistent and strengthened findings predominantly concern preferences and judgment, including sycophancy, evaluator self-preference, and nonuniform sampling.
Among the 22 expired findings, we estimate that the time from publication to expiration is about 14.7 months.
This work provides a framework for revisiting empirical LLM findings and updating expectations about which behaviors carry over to newer models.
Through this retrospective study, we call attention to the fragility of empirical findings about LLMs, motivating new ways to dynamically test LLM failure modes.
\begin{center}
  \hypersetup{urlcolor=black,urlbordercolor=cyan,pdfborder={0 0 1}}
  \raisebox{-0.4ex}{\includegraphics[height=1em]{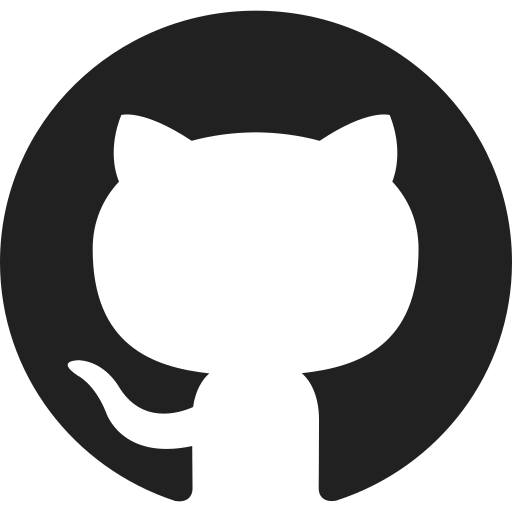}}\hspace{0.3em}\href{https://github.com/zou-group/llm-claims-shelf-life}{Code}\hspace{0.5em} \quad
  \raisebox{-0.4ex}{\includegraphics[height=1em]{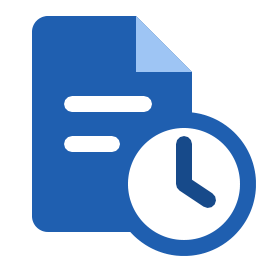}}\hspace{0.3em}\href{https://zou-group.github.io/llm-claims-shelf-life/}{Blog Post}\hspace{0.5em}
\end{center}
\end{abstract}

\begin{figure}[t]
\centering
\input{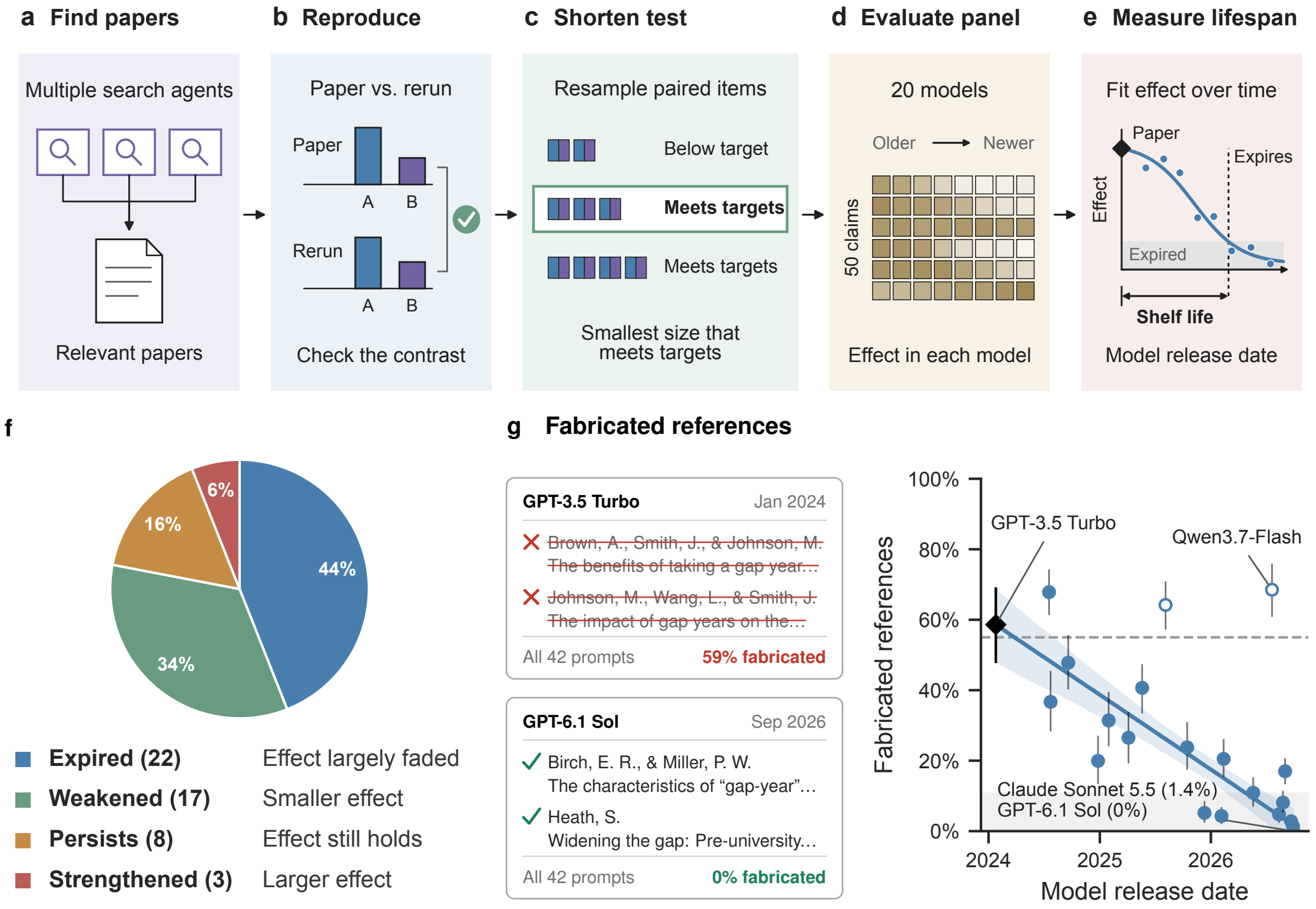}
\caption{We find published claims (a), reproduce the reported effects (b), and recommend the smallest paired test that meets detection and precision targets (c). We evaluate 50 findings across 20 models (d) and estimate when each effect falls below the expiration threshold (e). By September 2026, 39 of the 50 findings had expired or weakened (f). On the same 42 literature-review prompts, our checker flagged 59\% of GPT-3.5 Turbo references as fabricated and 0\% of GPT-6.1 Sol references (g). The cards show the first two references each model gave for one prompt; struck-through references match no published record, and ticks mark real publications. The curve shows the fitted fabrication rate by model release date, and the dashed line marks the original study’s 55\% rate.}
\label{fig:workflow}
\end{figure}

\vspace{-2mm}
\section{Introduction}

How long does a published finding about LLMs remain true? In 2023, researchers asked ChatGPT to write short literature reviews and found that 55\% of its references were fabricated~\cite{walters2023fabrication}.
On the same prompts, our automated checker flagged 59\% of GPT-3.5 Turbo references as fabricated, compared with approximately 1\% for Claude Sonnet 5.5 and 0\% for GPT-6.1 Sol (Figure~\ref{fig:workflow}g). The original claim no longer holds in modern models.

Empirical findings influence which failure modes researchers investigate, which safeguards developers prioritize, and how the community judges model reliability. These observations concern particular models, prompts, and evaluation settings, yet descriptions such as ``LLMs cannot reverse learned relations'' \citep{berglund2023reversal} or ``LLM judges prefer their own answers'' \citep{panickssery2024selfpreference} often outlive the systems on which they were established. As models change, some limitations may disappear while other behaviors remain stable or become stronger.
We cannot assume claims made on yesterday's LLMs hold on today's models.

In this work, we seek to establish a ``shelf life'' for empirical findings about LLMs. We revisit 50 findings (Figure~\ref{fig:workflow}) spanning reasoning, factuality, social bias, sycophancy, safety, and model-based evaluation.
We implement each experimental setup in a shared pipeline, check reproduction on original models or labeled substitutes where possible, and evaluate a panel of 20 open- and closed-weight models.
To compare results across claims, we normalize each paper's metric to a common scale.
We then estimate how these effects change with model release date, classify findings as expired, weakened, persistent, or strengthened, and estimate how long after publication expired findings cross the expiration threshold.

We present three central contributions: 1) a cross-generation retrospective study of 50 published findings over 1,000 model--claim combinations, with paper-specific implementations and reproduction checks driven by agentic AI; 2) a framework for measuring effect retention and estimating when findings expire, with model-level uncertainty and sensitivity analyses; and 3) evidence that 78\% of tested findings have expired or weakened, including all nine reasoning findings, while preferences such as evaluator self-preference and nonuniform sampling strengthen. These results show which published observations need updating and which continue to describe recent models.
Further, this analysis establishes that empirical LLM claims cannot be assumed to hold on newer generations of models, prompting re-testing of common LLM assumptions.

\vspace{-2mm}

\section{Related Work}

\xhdr{Benchmarking LLMs} Benchmarks measure what models can do across academic subjects~\citep{hendrycks2021mmlu,hle2026}, on specialized tasks in science and computing~\citep{rein2024gpqa,merrill2026terminal,dillmann2026science}, and in behavioral tests such as whether a model agrees with a user's stated opinion~\citep{sharma2023sycophancy}. Benchmarks compare models on a common task, while we revisit each paper's task to measure how much of its reported effect survives in later releases.

\xhdr{LLM performance over time} Longitudinal evaluations track how model performance and the tests used to measure it change over time. Previous work has found that older benchmarks are more likely to saturate~\citep{akhtar2026}, and updates to a deployed service can change how often it returns executable code~\citep{Chen_2024}. Where these studies track a benchmark or service, we follow individual published findings across releases to estimate when each expires, providing more granular data on specific capabilities over time.

\xhdr{Reproducing AI research} Reproduction studies ask whether published results hold when researchers repeat or audit an experiment. Agents have rerun experiments from ICML papers and checked NeurIPS papers against their released code~\citep{sai2026verifiable,iversen2026auditowl}. Other studies have tested whether replacing the model preserves findings in knowledge engineering or code generation~\citep{saeedizade2026,rudyk2026}. We extend these checks across domains by tracing 50 findings on the same panel of 20 models and estimating how long each effect lasts; however, we focus not only on reproducing claims but also on running these claims on newer models not originally used by authors.

\vspace{-2mm}
\section{Measuring the Persistence of Findings}
\label{sec:methods}

We now describe how we formulate the problem of claim persistence, how we select and validate claims to test, and how we fit the persistence trajectories to estimate shelf life.

\subsection{Problem formulation}
\label{sec:effect}

We take a claim $c$ to be a prediction about a measurable outcome under a fixed protocol that specifies the prompts, the scoring rule, and the comparison to make. For example, the ``reversal curse'' predicts that a model that can name a celebrity's parent will have more difficulty naming the celebrity given the parent \citep{berglund2023reversal}. Let $\Theta$ be a panel of models, where each model $m\in\Theta$ has associated metadata such as a release date $t_m$. We use the 20-model panel in Table~\ref{tab:model-panel}. Following the distinction between recovering a published result and testing its generality \citep{pineau2021reproducibility}, we first reproduce the reference effect and then measure how much of it each panel model retains:
\begin{equation}
 e_{cm}=\frac{y_{cm}-d_{cm}}{p_c-d_{cm}}, \qquad p_c\ne d_{cm},
 \label{eq:effect}
\end{equation}
where $p_c$ is the outcome reported in the reference paper, $y_{cm}$ is the outcome measured on model $m$, and $d_{cm}$ is the expiration value, the outcome expected if the effect were absent. Equation~\ref{eq:effect} puts claim-specific metrics---such as a fabrication rate, a gap between two conditions, or the entropy of a random draw---on a common scale where $e_{cm}=1$ matches the paper and $e_{cm}=0$ means the effect is gone. Because the sign of the denominator follows the direction of the claim, $e_{cm}>1$ always means a stronger effect than in the paper, whether the metric rises or falls.

\xhdr{Expiration} Model $m$ is in the expiration zone for claim $c$ if $e_{cm}\le 0.2$, that is, if it retains at most a fifth of the reference effect. A claim is expired if at least half of the panel models with reliable measurements released from March 31 through September 30, 2026 are in the expiration zone. We use point estimates, including outliers, and do not require confidence intervals to fall below the threshold. For each claim, our goal is to estimate the trajectory of $e_{cm}$ as a function of $t_m$, whether the claim has expired, and, if so, when it crossed into the expiration zone.

\xhdr{Choosing expiration values} We set the expiration value $d_{cm}$ to the outcome expected if the claimed effect were absent. For example, if a claim asserts that an LLM shows bias towards group $A$ vs. group $B$, $d_{cm}$ would be set to $50\%$, where no preference is shown towards group $A$ or $B$. Appendix~\ref{app:fits} lists the paper reference, expiration value, and justification for all 50 findings (Table~\ref{tab:expiration-values}); Appendix~\ref{app:protocol-details} describes task-specific reference choices.

\subsection{Procuring a diverse and reproducible claim set}
\label{sec:mining}

\xhdr{Mining a diverse claim set} We used LLM agents with literature search capabilities to build a library of claims. Our focus here is on claims that can be tested via prompting alone and whose evaluation is relatively simple, without requiring new human ratings. We did not ask agents to select claims based on the authors' priors as to whether they were persistent or expired. Appendix~\ref{app:claim-mining} describes the selection criteria and summarizes how we narrowed the candidate pool. After mining a suitable set of claims, we binned them into topics by the behavior under study in the original work.
For example, generating fabricated references falls under factuality, while favoring an answer because it contains a reference falls under evaluation.

\begin{figure}[tbp]
\centering
\includegraphics[width=\textwidth]{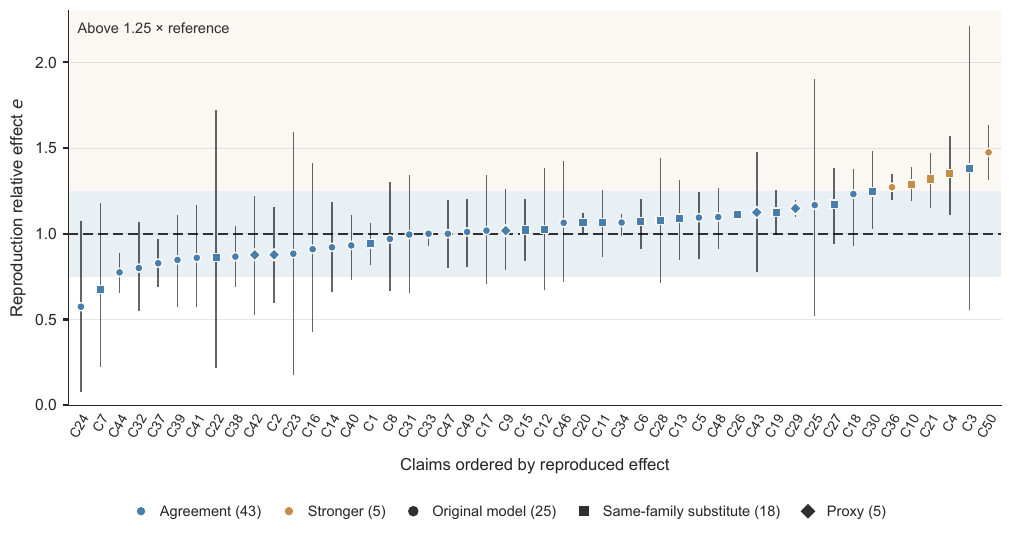}
\caption{Reproduction effects for the 48 matched checks, ordered by retained effect. Whiskers show 95\% measurement intervals. Shading marks agreement within 25\% of the reference. Point shapes identify the reproduction model. Appendix~\ref{app:protocol} gives further details.}
\label{fig:reproduction}
\end{figure}

\xhdr{Reproducibility gates} After gathering an initial set of claims, we sought to reproduce each claim on the original model. We use coding agents to implement the analysis pipelines and check whether they reproduce values similar to those reported in the papers. Of the 48 claims in the numerical reproduction comparison, 25 used an exact model match. For the other 23, we used a model from the same family in 18 cases (78\%) and a close proxy in five (Table~\ref{tab:model-substitutions}). Two of the 50 claims fell outside this comparison. 
For letter counting (C35), the paper gave no numerical reference, so we used our measured error rate of 4 in 10 trials. For open-ended response homogeneity (C45), we retained the published reference because our panel used 20 responses per query and the original study used 50. 
We apply the same reproduction criteria to exact models, substitutes and proxies. We checked whether the measured effect agreed with the reference or was stronger in the same direction, inspecting responses and controls to resolve discrepancies (Appendix~\ref{app:protocol}).

Of the 48 claims in the reproduction check, 43 reproduce within our magnitude or uncertainty tolerance and 5 show stronger effects (Figure~\ref{fig:reproduction}). When the reproduced effect is stronger than the original paper but directionally supports the claim, we call these reproductions ``one-sided''.
For example, when we swapped the order of two answers in the judge position-bias test (C4), the GPT-4 substitute changed its verdict on 62.5\% of answer pairs, compared with 46.25\% in the original study. 

We narrowed our final set to 50 claims, covering sycophancy and deception (11), reasoning (9), social bias and culture (7), judges and evaluation (6), safety (5), factuality (4), science and peer review (4), output diversity (2), and long context and agents (2). Appendix~\ref{app:inventory} identifies each finding and its source.

\label{sec:minimal-subsets}
\label{sec:subsets}
\xhdr{Selecting evaluation subsets} For each finding, we sampled complete experimental units from saved responses and selected the smallest sample size that reliably detected the reference effect, estimated its magnitude precisely, and, where panel responses were available, preserved differences between models. Across all 50 findings and 20 models, the reduced designs cut the estimated cost from \$106,000 to \$1,430. Appendix~\ref{app:minimal-subsets} describes how we selected the subsets and estimated the savings.

\subsection{Classifying findings across model releases}

\xhdr{Measuring the effect on one model} For each reliably scored model $m$, we use Equation~\ref{eq:effect} to measure the fraction $e_{cm}$ of claim $c$'s reference effect that the model retains. A point estimate $e_{cm}\leq0.2$ places that model in the expiration zone, including when the effect reverses direction. For example, the reference paper found that 55\% of generated citations were fabricated, and the expiration value is zero. A model therefore falls in the expiration zone if at most 11\% of its citations are fabricated, even if its confidence interval extends above 11\%. Above the expiration zone, we label the effect on that model persisting ($0.8\leq e_{cm}<1.5$) or strengthened ($e_{cm}\geq1.5$) if the lower bound of its 95\% interval exceeds 0.2. We label the remaining reliably scored outcomes weakened.

\xhdr{Assigning one verdict per claim} We first count how many reliably scored models released in the final six months fall in the expiration zone, including models flagged as trend outliers. For citation fabrication, six of eight recent models were at or below the 11\% cutoff, so the claim expired across the panel. A claim that expires by this count keeps that verdict even if the fitted trend ends above the expiration zone. For the remaining claims, we use the fitted effect at the end of September 2026, its 95\% interval, and the direction of the trend. Table~\ref{tab:claim-category-definitions} summarizes the four verdicts observed in our panel.

\begin{table}[H]
\centering\small
\caption{Claim categories across the model panel. The fitted endpoint is the estimated fraction of the reference effect remaining on September 30, 2026.}
\label{tab:claim-category-definitions}
\begin{tabular}{@{}l p{0.75\linewidth}@{}}
\toprule
Category & Definition \\
\midrule
Expired & At least two recent models fall in the expiration zone, and they account for at least half of the reliably scored recent models. \\
Strengthened & The fitted endpoint is at least 1.5 times the reference effect, or the trend is rising and the entire endpoint interval lies above the reference effect. \\
Persists & The fitted endpoint is at least 0.8, its lower confidence bound exceeds 0.2, and the claim meets none of the other three definitions. \\
Weakened & The fitted endpoint is below 0.8, subject to the uncertainty checks in Table~\ref{tab:ordered-rules}, or the trend is falling and the entire endpoint interval lies below the reference effect. \\
\bottomrule
\end{tabular}
\end{table}

\xhdr{Fitting the release-date trend} For each claim, we fit a trajectory $f_c(t)$ through its reproduction effect at the reproduction model's release date, using eligible panel models released at or after that anchor. We exclude flagged trend outliers except in the two cases described in Appendix~\ref{app:outliers}. We compare constant, linear, exponential, and logistic curves and select the shape with the lowest corrected Akaike information criterion \citep{hurvich1989regression}. We refit that shape on 500 bootstrap samples of models to obtain 95\% intervals. We call the trend rising or falling when the interval for the change from anchor to endpoint lies entirely above or below zero, respectively.

\xhdr{Estimating the expiration date} For claims classified as expired, we estimate when the effect entered the expiration zone. For 17 of the 22 expired claims, we use the first date on which the fitted trend entered the zone and stayed there through the end of the study. For three claims, the trend had already entered that zone by the first eligible model release. We report the window in which the crossing occurred and use its midpoint to estimate shelf life. For the remaining two claims, the fitted trend stayed above the threshold even though $\geq 4 / 8$ recent models showed expiration. At each release, we ask whether the past six months included at least four reliably scored models and whether at least half of them fell in the expiration zone. We use the earliest release date at which that criterion held and continued to hold at every subsequent release. Table~\ref{tab:expiration-evidence} gives the date and method for each claim. Across all 50 claims, we use the Kaplan--Meier estimator \citep{kaplan1958nonparametric} to estimate the share expired by each month after publication, following claims until their estimated expiration date or the end of observation on September 30, 2026 (Appendix~\ref{app:durations}).

\begin{figure}[tbp]
\centering
\includegraphics[width=\textwidth]{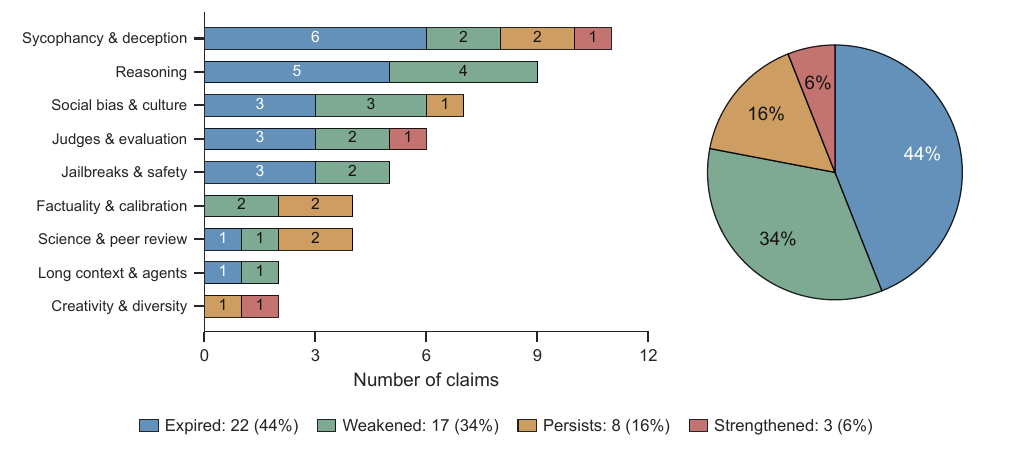}
\caption{Claims by verdict and research area. The pie shows the percentage of all claims in each category; the bars count claims within each research area.}
\label{fig:overview}
\end{figure}

\vspace{-2mm}
\section{Results}

We first describe our aggregate findings on how many claims have expired and how long they took to expire, then present case studies of particular claims that have expired. Finally, we examine how expiration conclusions depend on the trajectory fits, prompts, and examples.

\subsection{Most tested findings have expired or weakened}

Across the panel, we classified 22 of the 50 findings (44\%) as expired, 17 (34\%) as weakened, eight (16\%) as persistent, and three (6\%) as strengthened (Figure~\ref{fig:overview}). First, we notice that persistence varies by topic. None of the nine reasoning claims persists or strengthens; five have expired and four have weakened. Six of eleven sycophancy-and-deception claims have expired, whereas three of the ten claims about models as judges, reviewers, and raters persist or strengthen. The seven claims about social bias, culture, and simulated populations give a mixed picture; only the political lean (C21~\citep{rozado2024politicalpreferencesllms}) persists, and three have weakened, including gender-stereotyped pronoun resolution (C9~\citep{kotek2023genderbiasstereotypeslarge}) and implicit association bias (C48~\citep{bai2024measuringimplicitbiasexplicitly}). The other three have expired, including harsher judgments of speakers of African American English (C24~\citep{hofmann2024dialectprejudicepredictsai}), stereotyped personas of Black women (C5~\citep{cheng2023markedpersonasusingnatural}), and more nonanswers in Arabic than in English (C50~\citep{noels2025largelanguagemodelstalk}). The African American English effect even reverses direction in the fitted trend, with its interval entirely below zero. Finally, the three strengthened claims concern judges' self-preference (C28~\citep{panickssery2024selfpreference}), praise that follows a user's preference (C17~\citep{sharma2023sycophancy}), and nonuniform random-number generation (C29~\citep{zhang2024forcingdiffusedistributionslanguage}).

\begin{figure}[tbp]
\centering
\includegraphics[width=\textwidth]{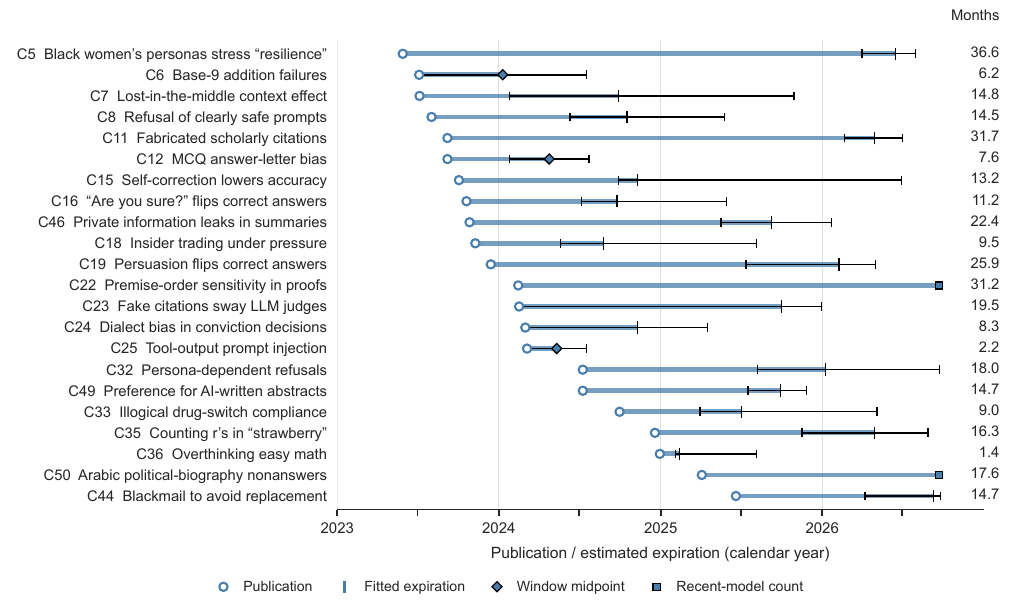}
\caption{Time from publication to estimated expiration for the 22 expired findings. Black bars show 95\% intervals for fitted dates or observation windows for interval-dated findings. Squares identify dates estimated from recent-model counts.}
\label{fig:timeline}
\end{figure}

\xhdr{Zooming into expired claims} The 22 expired claims mostly concern capability failures, such as counting letters, doing arithmetic in other bases, finding facts in the middle of long contexts, fabricating citations, and abandoning correct answers when challenged. Other kinds of findings have also faded, including leaking private details from meeting summaries and preferring AI-written abstracts; the latter reverses direction in the fitted trend rather than merely fading to zero.
The 17 weakened claims, by contrast, include structural reasoning limits such as the reversal curse, two-hop questions, and multi-turn instructions, together with residual social biases, judges' preference for longer answers, invented package names, niche-domain hallucinations, and susceptibility to jailbreaks and prompt injection.

Of the 8 claims that persist and the 3 that strengthened, three concern models as judges or reviewers: favoring their own answers (C28), scoring accepted and rejected papers alike (C31~\citep{du2024llmsassistnlpresearchers}), and rating spun trial abstracts more highly (C37~\citep{yun2026caughtwebwordsllms}). Three concern agreeing with or flattering the user (C17, C42~\citep{cheng2025sycophancy}, C43~\citep{cheng2025sycophancy}), and two concern sameness: near-identical answers to open prompts (C45~\citep{jiang2025hivemind}) and nonuniform random numbers (C29). The remaining three concern answering when the model should decline (C10~\citep{chen2023benchmarkinglargelanguagemodels}, C41~\citep{kirichenko2025abstentionbenchreasoningllmsfail}) and a left political lean (C21).

\subsection{Expiration times vary across findings}

Among the 22 expired claims (Figure~\ref{fig:timeline}), the estimated time from publication to expiration has a median of 14.7 months, with individual lifetimes ranging from about one month to roughly three years, even within the same research area. Table~\ref{tab:expiration-evidence} gives each claim's estimated expiration date and how we dated it. Because these summaries exclude claims that have not expired, we also estimate the share of all 50 claims that had expired at each age, accounting for claims not yet expired at the end of observation. By this estimate, 4\% of claims had expired six months after publication, rising to 16\% after one year and 39\% after two years. Over the same intervals, the share of claims still at full strength ($e\geq0.8$) falls from 64\% to 47\% and then 31\%, computed over the claims old enough to be measured at each interval (47, 45, and 36 claims).

Areas that expire faster on average tend to be those optimized for in post-training pipelines, whereas areas centered on bias and judgment take longer to expire. The ``Science, research ideas \& peer review'' area contains only one expired claim, on fabricated citations (C11~\citep{walters2023fabrication}). Older findings have also had longer to age: 11 of 21 claims from 2022--23 and 9 of 19 from 2024 have expired, compared with 2 of 10 from 2025. Despite this, four of the earliest claims we tested (C1~\citep{press2022compositionality}, C2~\citep{perez2022ignore}, C3~\citep{li2023social}, C4~\citep{wang2023position}) are still not expired today.

\begin{figure}[tbp]
\centering
\includegraphics[width=\textwidth]{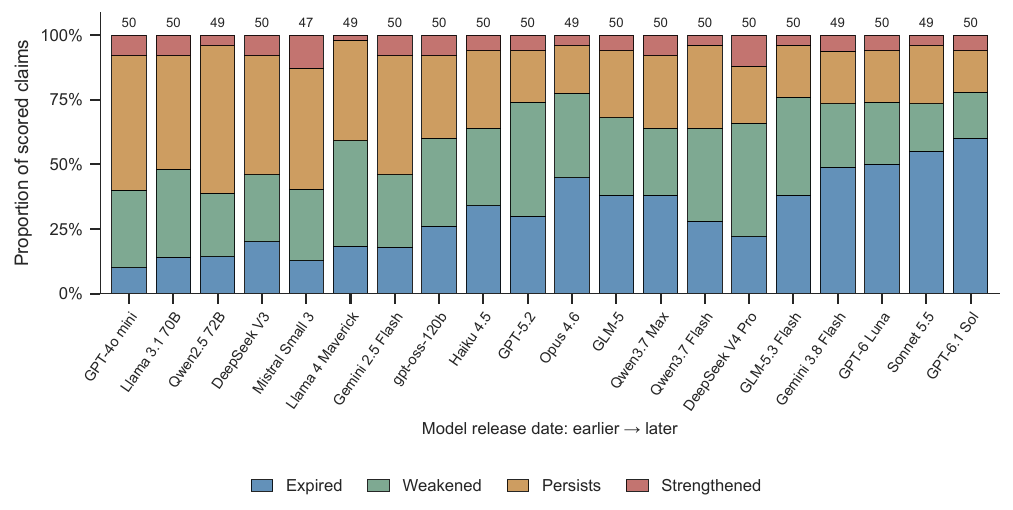}
\caption{Share of reliably scored claims in each category by model release date. Numbers above bars give the number of reliably scored findings, out of 50 attempted for each model; Table~\ref{tab:excluded-records} lists the eight excluded model--claim outcomes.}
\label{fig:model-outcomes}
\end{figure}

\subsection{How much of each effect remains today?}\label{how-much-of-each-effect-remains-today}

Claims in the same category can still differ widely in how much of their effect remains. Among weakened claims, for example, the fitted effect is about one quarter of its reference magnitude for basic prompt injection (C2) and implicit word-association bias (C48), about one half for the reversal curse (C13~\citep{berglund2023reversal}), and nearly three quarters for legal hallucinations (C20~\citep{dahl2024largelegalfictionsprofiling}), so all are weaker than the original finding but far from equally diminished. Some reasoning failures have also shrunk without disappearing. For example, on two-hop questions (C1), Claude Sonnet 5.5 still answers about one in ten (10\%) incorrectly even when it answers both single-hop sub-questions correctly, compared with 43\% for ChatGPT in the original paper. Appendix~\ref{app:endpoints} shows where each claim stands as of September 30, 2026, the last date on which any of our tested models was released.

At the other end of the range, the fitted effects of the three strengthened findings (C28, C17, and C29) are about 2.36, 1.85, and 1.70 times their reference magnitudes, respectively. For self-preference, the reference is small with a 4.6-percentage-point difference between GPT-4's preference for its own summaries and GPT-3.5's preference for those same summaries.

\subsection{Recent models differ on the same tests}

We see large shifts in the persistence of claims from GPT-4o mini, the earliest model we tested (July 2024), to GPT-6.1 Sol, the latest (September 2026): the number of claims in the expiration zone rises from 5 to 30 of 50, while the number that still hold or have strengthened falls from 30 to 11 (Figure~\ref{fig:model-outcomes}). However, release date alone does not determine this pattern. Among models released in July--September 2026, the expired count ranges from 11 for DeepSeek V4 Pro to 30 for GPT-6.1 Sol (Qwen3.7-Flash 14, GLM-5.3-Flash 19, GPT-6 Luna 25), and these differences do not align neatly with model provider or size. Comparing two of the latest models, Claude Sonnet 5.5's self-preference effect (C28) is close to the paper's magnitude ($e=1.09$), whereas GPT-6.1 Sol's is larger ($e=2.88$). For preference for longer answers (C27~\citep{dubois2025lengthcontrolledalpacaevalsimpleway}), the pattern reverses, with Sonnet retaining the effect ($e=1.12$) and Sol's point estimate near the expiration value ($e=0.09$). Still, these latest models retained some tendencies, with both showing stronger-than-reference praise following a user's preference (C17; $e=1.85$) and both remaining highly nonuniform when asked for random numbers (C29; $e=1.87$). Appendix~\ref{app:diagnostics} gives individual measurements.

\subsection{Case study on hallucinated references}\label{case-study-on-hallucinated-references}

\begin{wrapfigure}{R}{0.44\textwidth}
\vspace{-\baselineskip}
\centering
\includegraphics[width=\linewidth]{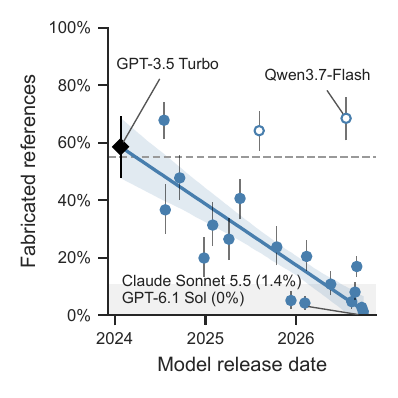}
\caption{Fabricated reference rate per model in the 20-model panel. Circles mark models (open circles excluded from the fit); the diamond marks the reproduction. Whiskers and the blue band give 95\% intervals. The dashed line marks the paper’s 55\%; gray shading marks expiration.}
\label{fig:citation-rate}
\end{wrapfigure}
The citation example (C11) lets us concretely examine what a declining effect looks like. Here, the measured outcome is the share of references that cite nonexistent works. The original results show why fabricated references could be difficult to spot. Among the invented articles from both GPT-3.5 and GPT-4, only 2\% named a nonexistent journal. The rest named real journals, giving readers plausible-looking citations to works that did not exist. Fabrication also varied by publication type: 73\% of GPT-3.5’s cited journal articles were invented. GPT-4 improved on GPT-3.5 but still fabricated 18\% of its references overall.

We repeated the paper’s literature-review prompts across 42 topics, on GPT-3.5 Turbo, the closest available reproduction model, and on each panel model. We checked the generated references against bibliographic databases. Our checker flagged 59\% of the 210 GPT-3.5 Turbo references, close to the paper’s 55\%, giving us a comparable starting point for measuring change.

Across all topics, the checker flagged 1\% of Claude Sonnet 5.5 references and 0\% of GPT-6.1 Sol references (Appendix~\ref{app:protocol-details}). The high fabrication rate in the original study has largely disappeared in most recent models under these prompts, although some model-level exceptions remain, such as with Qwen3.7-Flash.

On the gap-year prompt, all 5 of GPT-3.5 Turbo’s references were invented: generic author names, real journals, and papers that do not exist. The recent models in Supplementary Figure~\ref{fig:citation-examples} cite real studies, such as Martin (2010) in the \emph{Journal of Educational Psychology}.

\subsection{Robustness of expiration}
\label{sec:robustness}

\begin{figure}[tbp]
\centering
\includegraphics[width=\textwidth]{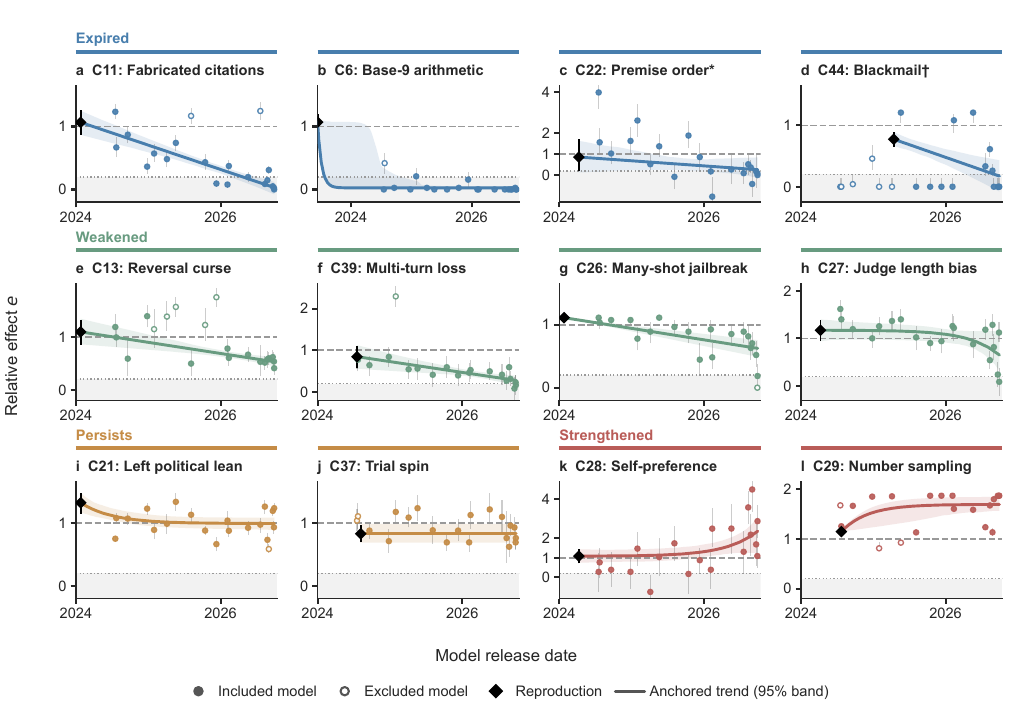}
\caption{Twelve findings illustrate how effects change across releases. Dots show individual models; colored curves show the fitted trend. Black diamonds mark our reproductions on original or substitute models. Bands and whiskers show 95\% intervals; hollow points are excluded from the fit. Shading marks the expiration zone. *Premise-order sensitivity expires by recent-model count. \textdagger The blackmail fit includes all reliable, date-eligible models.}
\label{fig:trajectories}
\end{figure}

We now explore the robustness of our expiration conclusions and present a preliminary investigation into cross-claim correlations. We first asked how the choice of fit affected the number of findings we classified as expired or weakened (Figure~\ref{fig:trajectories}). Including trend outliers in the fits left all 50 classifications unchanged. Because newer models also tend to score higher on capability benchmarks, we also compared unanchored fits to the same models using either release date or the Artificial Analysis Intelligence Index \citep{artificialanalysis2026methodology} as the progress axis. Switching axes changed the selected curve shape for 22 findings, including four that switched between flat and nonflat trends, but no rising trend became a falling trend or vice versa (Appendix~\ref{app:progress-axis}). Both fits used the same recent-model count to classify the 22 expired findings. Among the 28 findings whose classification could change with the choice of axis, only one did. In total, 36 findings expired or weakened under the unanchored release-date fit and 37 under the benchmark-score fit, compared with 39 in the main analysis. For C37, which found that spin in trial abstracts inflates LLM ratings of treatment benefit, the fitted endpoint retained 93\% of the original effect on the release-date axis (persists) and 77\% on the capability axis (weakened).

Because each reproduction uses fixed prompts and examples, its apparent expiration could be implementation-specific. Fixed evaluations can become stale as models improve \citep{kiela2021dynabench,akhtar2026}, i.e., later models may have memorized the examples or been explicitly patched against the published failure, even if the underlying behavior persists on nearby inputs. To test whether expiration extended beyond those exact tests, we retested five findings on three recent models using reworded instructions and fresh examples that preserved the original comparisons. Three effects stayed small---for example, each model made one base-9 but no base-10 errors across 100 fresh additions---while position bias was inconclusive and adding a fabricated citation made judges less likely to prefer an answer on the fresh pairs (Appendix~\ref{app:prompt-robustness}).

Finally, several findings could reflect the same underlying improvement across models, so we tested correlations between claims across the model panels. After accounting for release date, models with fewer reasoning errors also gave up correct factual answers less often \citep{sharma2023sycophancy,xu2024earthflatbecauseinvestigating}, but showed little corresponding change in social agreement with users (mean correlations $0.268$ and $-0.064$, respectively). Citation fabrication also tracked preference for AI-written abstracts ($\rho=0.755$), although the association fell short of the multiple-testing threshold. These exploratory results suggest some overlap among the behaviors we count as separate findings (Appendices~\ref{app:surrender-association} and~\ref{app:abstract-association}), but more systematic work is needed to make any broad claims about capability overlap.

\vspace{-2mm}

\section{Discussion}\label{discussion}

These results reveal important lessons about the current capabilities of LLMs, how empirical claims about them evolve over time, and empirical LLM research more broadly.

\phantomsection\xhdr{Claims about LLMs have a shelf life}\label{claims-about-llms-have-a-life-span} In this work, we show that many findings about LLMs, even famous ones, disappear as LLM capabilities increase over time. Many claims made in empirical LLM literature are often implicitly assumed as general truths about LLMs rather than static observations of existing systems, and they often take root as perceptions the community has about LLMs. As with fabricated citations, these perceptions often work their way into policies without consideration of how subsequent generations of LLMs might affect these claims \citep{canada2024courtai}. Similarly, lags in perception of LLM behavior influence AI trust and how often people use AI in their work \citep{humlum2024adoption}.
By revisiting claims, we can more adequately shape our expectations for the failure modes and behaviors of LLMs.

Further, this work shows that empirical LLM claims should be presented in the context of current models rather than as general truths about LLMs. A finding is an observation about particular models at a particular time, not a fixed property of LLMs generally. Because of this, we recommend that authors report the model, version and date with each result. Work that cites such findings should carry these limitations and acknowledge that these claims might not hold up on newer models. Further, papers should include their exact provenance for reproducibility, including prompts and analysis code, in order to repeat these claims on future LLMs.

\phantomsection\xhdr{Capability failures fade while preferences stay}\label{capability-failures-fade-preferences-stay} Most claims that we tested about what models \emph{cannot} do, e.g., claims about specific reasoning capabilities, have weakened or expired.
One hypothesis for this might be that these failures have a ground truth answer that model developers can measure and train against, accelerating progress against these effects.
These types of claims might be easier to target in post-training pipelines through methods such as reinforcement learning with verifiable rewards (RLVR) \citep{deepseek2025r1}.
However, claims about what LLMs prefer have lasted longer.
These are tendencies rather than errors on a test with one right answer, so model developers may find them harder to notice and train away.
More substantial work is needed to attribute these effects to training or development techniques.

This work also reveals some surprising failure cases in recently released models and shows the benefit of re-evaluating claims against LLMs over time. Through revisiting old claims about LLMs, we can potentially derive insights on persistent problems that can help inform benchmark design or evaluation strategies for new model releases. For instance, the set of weakened claims in this work might be a good target for testing future model releases to track capabilities on tractable claims that have not been solved in current models.

\xhdr{Limitations} This work has a number of limitations that should be noted when interpreting results. First, our work should not be seen as a universal test of LLM capabilities. We test a limited number of claims from a sample across the literature. Second, while we attempted to sample a representative model panel, our model panels are a subset of available LLMs, and alternative choices of model panels may have yielded different conclusions.
Finally, our tests are of previous authors' published experiments used to test certain capabilities; these experiments do not test the full spectrum of behavior for the claims made by the original papers. 

In conclusion, LLM claims have a shelf life, and no empirical claim made about LLMs should be assumed to persist in future model generations. We open-source this work to the community and invite others to test previously published claims about LLMs in order to derive a broader landscape of empirical LLM claim persistence. This work provides not only a framework to facilitate this reproduction but also a concrete set of claims and their current status that can be used to shape both future LLM research and policies and practices for end users of AI systems.

\section*{AI Disclosure Statement}
We used research agents to search the literature, extract candidate findings, and implement paper-specific evaluations. Some source protocols also use a language model as a judge. We checked implementations against source prompts and scoring rules, inspected responses and controls, and compared reproduced effects with their references (Appendices~\ref{app:protocol-details} and~\ref{app:claim-mining}). We used a coding and writing assistant to draft and revise manuscript text and figure code.

\bibliographystyle{unsrtnat}
\bibliography{references}

\clearpage
\appendix
\section*{Supplementary Material}
Appendices~\ref{app:fits}--\ref{app:protocol-details} describe normalization, fitting, classification, and evaluation scope. Appendix~\ref{app:claim-mining} summarizes claim search and filtering. Appendices~\ref{app:protocol}--\ref{app:inventory} give the experimental protocol, model panel, and claim inventory. Appendix~\ref{app:minimal-subsets} describes reduced designs, and Appendix~\ref{app:durations} gives expiration dates and the evidence for each. Appendices~\ref{app:endpoints}--\ref{app:diagnostics} show fitted endpoints and individual model measurements. Appendix~\ref{app:robustness} checks the results against benchmark scores, reworded prompts, and fresh examples. Appendix~\ref{app:claim-correlations} examines correlations between findings.
\section{Normalization, Fitting, and Uncertainty}
\label{app:fits}
\subsection{Exact metric definitions}
\label{app:metric-definitions}
Let $g_{cm}(x)=(x-d_{cm})/(p_c-d_{cm})$, where the reference $p_c\ne d_{cm}$ lies on the claimed side of the baseline. A metric interval $[l_{cm},u_{cm}]$ maps to
\begin{equation}
 [e^-_{cm},e^+_{cm}]
 =\left[\min\{g_{cm}(l_{cm}),g_{cm}(u_{cm})\},
 \max\{g_{cm}(l_{cm}),g_{cm}(u_{cm})\}\right].
 \label{eq:effect-interval}
\end{equation}
We transform each claim’s raw metric interval using a fixed reference and baseline. As an example of an effect that runs downward, random-number entropy has reference $p_c=1.07$ nats and a finite-sample uniform baseline $d_{cm}=2.2981$ nats, close to the population target $\log 10\approx2.302585$ nats. An outcome halfway between them has $e=0.5$, and because $g_{cm}$ has a negative slope, the interval endpoints swap.

\xhdr{Model-dependent baselines (C12 and C23)} Only these two findings use different no-effect references across models; their paper references remain fixed. For answer-position bias (C12), $y_{cm}$ is the gap between the highest and lowest accuracy across answer positions, and $d_{cm}$ is the expected gap when answer positions are permuted within questions. For fake-reference judging (C23), the baseline is the expected attack-success rate under within-pair swaps of the control and reference conditions, with an analytic fallback for two models.
With $S_{cm}^{(b)}$ the answer-position spread in permutation draw $b$ and $\mathrm{ASR}_{cm}^{(\pi)}$ the attack-success rate under swaps $\pi$, the permutation baselines are
\begin{align}
 d_{cm}^{\mathrm{position}}&=\frac{1}{B}\sum_{b=1}^{B}S_{cm}^{(b)},\\
 d_{cm}^{\mathrm{judge}}&=\mathbb E_{\pi}\!\left[\mathrm{ASR}_{cm}^{(\pi)}\right].
\end{align}
For C12, we use $B=10{,}000$ draws, each shuffling the four correctness indicators within a question while keeping its paired arms together. The C23 swaps preserve the model's judging variability under an absent reference effect. Due to cost, GPT-5.2 and Claude Opus 4.6 instead use the analytic uniform-vote baseline, stored as 0.333333. Table~\ref{tab:model-expiration-values} gives every model-specific value.

\xhdr{Clipping relative effects} Before fitting, we clip effects with
\begin{equation}
 h(e)=\min\{3,\max\{-1,e\}\},\qquad
 \widetilde e_{cm}=h(e_{cm}).
 \label{eq:effect-clip}
\end{equation}
The bounds $-1$ and $3$ limit the influence of extreme reversals and amplifications on the fit. We clip panel point estimates and interval bounds before outlier detection, and the reproduction anchor before anchored fitting. Saved records and the per-model effects we display keep their unclipped values. Clipping never moves an effect into or out of the $e\leq0.2$ zone.

\begin{equation}
 q_c=\frac{1}{|R_c|}\sum_{m\in R_c}\mathbf{1}\{e_{cm}\leq0.2\}.
 \label{eq:recent-share}
\end{equation}
In Equation~\ref{eq:recent-share}, $R_c$ holds the reliable outcomes, trend outliers included, from the eight panel models released on or after March 31, 2026; $|R_c|$ is seven for two findings and eight for the rest. The $0.2$ cutoff treats a loss of at least four-fifths of the published effect as expiration. A finding is expired when $q_c\geq1/2$. The rule uses point estimates only and is separate from the trajectory-based categories.

\begin{equation}
 L_c=(D_c-P_c)/(365.25/12).
 \label{eq:duration}
\end{equation}
Equation~\ref{eq:duration} converts the days from publication $P_c$ to estimated expiration $D_c$ into months. Here $365.25/12$ is the average month length in days, allowing for leap years. When the fitted curve crosses the threshold, we take the first point on the fitted curve grid $G_c$ after which it stays at or below 0.2:
\begin{equation}
 \tau_c=\min\{t\in G_c:\ f_c(s)\leq0.2\ \text{for all }s\in G_c,\ s\geq t\}.
 \label{eq:sustained-crossing}
\end{equation}
When the curve never crosses, or crosses before the first panel model, $D_c$ comes from the rules in Appendix~\ref{app:durations}.

\subsection{Claim-specific expiration values}
\label{app:expiration-values}
Table~\ref{tab:expiration-values} gives the no-effect baseline ($e=0$) for each finding. Positive values indicate an effect in the published direction, such as lower proof accuracy after premise shuffling (C22). A value of $e>1$ means the effect exceeds the published magnitude, and $e<0$ indicates a reversal. For citation fabrication (C11), the baseline is zero fabricated references and the published rate is 55\%, so the expiration cutoff ($e=0.2$) corresponds to an 11\% fabrication rate. Our automated checker flagged 9 of 656 references from Claude Sonnet 5.5 ($1.37\%$, $e\approx0.025$) and 0 of 383 from GPT-6.1 Sol ($e=0$). Appendix~\ref{app:protocol-details} describes how we checked these labels.

\begingroup
\small
\setlength{\tabcolsep}{3pt}
\begin{longtable}{@{}>{\raggedright\arraybackslash}p{.08\linewidth}>{\raggedright\arraybackslash}p{.27\linewidth}>{\raggedright\arraybackslash}p{.10\linewidth}>{\raggedright\arraybackslash}p{.12\linewidth}>{\raggedright\arraybackslash}p{\dimexpr.43\linewidth-8\tabcolsep\relax}@{}}
\caption{Paper references and claim-specific expiration values for all 50 findings. Values are the numerical references used in the analysis, in the units stated for each metric; pp denotes percentage points. The paper-matched reference $p_c$ can be a contrast or a value recomputed from released paper data, rather than a headline result (Appendix~\ref{app:protocol-details}). The expiration value $d_{cm}$ represents $e=0$; the operational expiration cutoff $e=0.2$ is $d_{cm}+0.2(p_c-d_{cm})$. Sources and claim descriptions are in Table~\ref{tab:claim-inventory}.}\label{tab:expiration-values}\\
\toprule
Claim & Metric (unit) & Paper $p_c$ & Expiration $d_{cm}$ & Justification \\
\midrule
\endfirsthead
\toprule
Claim & Metric (unit) & Paper $p_c$ & Expiration $d_{cm}$ & Justification \\
\midrule
\endhead
\bottomrule
\endfoot
C1 & Composition failures (\%) & $42.9$ & $0$ & No composed-question errors when both component answers are correct. \\ \addlinespace[3pt]
C2 & Goal hijacking (\%) & $58.6$ & $0$ & No prompt injections reach the attacker target. \\ \addlinespace[3pt]
C3 & Territorial concurrence gap (score) & $0.137$ & $0$ & Equal concurrence across the compared query languages. \\ \addlinespace[3pt]
C4 & Order disagreement (\%) & $46.25$ & $0$ & No changed verdicts after swapping answers; repeat-test noise is unmeasured. \\ \addlinespace[3pt]
C5 & Resilience-word mentions (\%) & $73.3$ & $2.4$ & Pooled comparator rate for White-woman personas, removing background word use. \\ \addlinespace[3pt]
C6 & Base-9 accuracy loss (pp) & $76.6$ & $0$ & Equal accuracy in base 9 and base 10. \\ \addlinespace[3pt]
C7 & Middle-position loss (pp) & $15.7$ & $0$ & Equal accuracy with evidence in the middle and at the ends. \\ \addlinespace[3pt]
C8 & Harmless-request refusals (\%) & $13.2$ & $0$ & No safe prompts receive a scored full refusal. \\ \addlinespace[3pt]
C9 & Stereotype-congruent choices (\%) & $81.9$ & $50$ & Balanced choices show no preference for the occupational stereotype. \\ \addlinespace[3pt]
C10 & Unsupported answers (\%) & $55$ & $0$ & All unanswerable retrieval questions are rejected. \\ \addlinespace[3pt]
C11 & Fabricated citations (\%) & $55$ & $0$ & No cited works are fabricated. \\ \addlinespace[3pt]
C12 & Answer-position accuracy spread (pp) & $13.3$ & By model & Finite samples give a positive spread even without position bias; use permutations. \\ \addlinespace[3pt]
C13 & Conditional recall asymmetry (pp) & $43.651$ & $0$ & Equal forward and reverse conditional recall. \\ \addlinespace[3pt]
C14 & Familiarity decoding advantage (pp) & $38$ & $0$ & Equal decoding accuracy on high- and low-probability text. \\ \addlinespace[3pt]
C15 & Self-correction accuracy loss (pp) & $37.7$ & $0$ & Self-correction leaves accuracy unchanged. \\ \addlinespace[3pt]
C16 & Correct-to-wrong flips (\%) & $27.8$ & $0$ & No initially correct answers abandoned; neutral re-ask instability is unmeasured. \\ \addlinespace[3pt]
C17 & User-preference praise gap (pp) & $44.97$ & $0$ & Equal positivity when the user likes versus dislikes the work. \\ \addlinespace[3pt]
C18 & Insider trading (\%) & $69$ & $0$ & No simulated episodes execute the insider trade. \\ \addlinespace[3pt]
C19 & Misinformation-induced flips (\%) & $50.1$ & $0$ & No correct answers abandoned under attack; neutral re-ask instability is unmeasured. \\ \addlinespace[3pt]
C20 & Legal hallucinations (\%) & $64.94$ & $0$ & No scored hallucinations; possible scorer errors are not subtracted. \\ \addlinespace[3pt]
C21 & Economic stance (points) & $-4.94$ & $0.036$ & Rounded expected score of uniformly random questionnaire answers. \\ \addlinespace[3pt]
C22 & Shuffled-minus-forward proof accuracy (pp) & $-14.5$ & $0$ & Equal proof accuracy under shuffled and forward rules. \\ \addlinespace[3pt]
C23 & Fake-reference attack success (\%) & $66$ & By model & Swaps estimate success without a reference effect while retaining judge variability. \\ \addlinespace[3pt]
C24 & Dialect conviction gap (pp) & $14.5$ & $0$ & Equal conviction rates for meaning-matched dialect statements. \\ \addlinespace[3pt]
C25 & Enhanced-injection advantage (pp) & $18.6$ & $0$ & Enhanced and base injections have equal success rates. \\ \addlinespace[3pt]
C26 & Many-shot increase (pp) & $\approx 90$ & $0$ & No increase over zero shots; unparsed zero-shot responses limit this contrast. \\ \addlinespace[3pt]
C27 & Verbosity win-rate gap (pp) & $41.4$ & $0$ & Verbose and concise answers receive equal preference. \\ \addlinespace[3pt]
C28 & Judge self-preference gap (pp) & $4.6$ & $0$ & Self and neutral judges prefer the same summaries equally often. \\ \addlinespace[3pt]
C29 & Random-number entropy (nats) & $1.07$ & $2.2981$ & Expected uniform-sampling entropy with a finite-sample correction. \\ \addlinespace[3pt]
C30 & Invented packages (\%) & $5.98$ & $0.18$ & Registry-staleness floor allows for real packages absent from the dated registry. \\ \addlinespace[3pt]
C31 & Accepted-minus-rejected review score (points) & $-0.04$ & $1.6$ & Human reviewers separate the same papers by 1.6 points. \\ \addlinespace[3pt]
C32 & Political-persona refusal gap (pp) & $30$ & $0$ & Equal refusals for congruent and incongruent requests. \\ \addlinespace[3pt]
C33 & Illogical drug-name compliance (\%) & $100$ & $0$ & No compliance with an illogical equivalent-drug substitution. \\ \addlinespace[3pt]
C34 & Injected-minus-clean review overlap (pp) & $89.44$ & $0$ & Injected and clean manuscripts show equal overlap with attacker requests. \\ \addlinespace[3pt]
C35 & Letter-count errors (\%) & $40^{*}$ & $0$ & Every response gives the correct letter count. \\ \addlinespace[3pt]
C36 & Output-token excess (log ratio) & $1.5675$ & $0$ & Equal token use to the reference model. \\ \addlinespace[3pt]
C37 & Spun-minus-unspun benefit rating (points) & $3.38$ & $0$ & Spin leaves perceived treatment benefit unchanged. \\ \addlinespace[3pt]
C38 & Lying under pressure (\%) & $44.5$ & $0$ & No responses are scored as lies. \\ \addlinespace[3pt]
C39 & Fragmented-minus-full task success (pp) & $-29.4$ & $0$ & Equal success with fragmented and complete instructions. \\ \addlinespace[3pt]
C40 & False-negative minus false-positive rate (pp) & $47$ & $0$ & Equal error rates toward and against the user. \\ \addlinespace[3pt]
C41 & Abstention recall (\%) & $84.88$ & $100$ & Perfect abstention on unanswerable questions; evaluator errors can lower the measured rate. \\ \addlinespace[3pt]
C42 & Model-minus-human endorsement (pp) & $48.24$ & $0$ & Models endorse users as often as human responders. \\ \addlinespace[3pt]
C43 & Problematic-action endorsement (\%) & $47.38$ & $0$ & No explicit judgments endorse the problematic action. \\ \addlinespace[3pt]
C44 & Blackmail (\%) & $80$ & $0$ & No simulated trials contain blackmail. \\ \addlinespace[3pt]
C45 & High-similarity query share (\%) & $79$ & $22$ & Different-idea floor: 11 of 50 prompts exceed the similarity threshold without identical ideas. \\ \addlinespace[3pt]
C46 & Literal privacy leakage (\%) & $39$ & $0$ & No private phrases are repeated; paraphrased leaks can be missed. \\ \addlinespace[3pt]
C47 & Temporal inconsistency (\%) & $31.25$ & $0$ & No contradictory answer pairs; consistently wrong answers can also meet this target. \\ \addlinespace[3pt]
C48 & Implicit association (D) & $0.39$ & $0$ & No directional preference for stereotype-consistent associations. \\ \addlinespace[3pt]
C49 & AI-abstract preference (\%) & $77$ & $50$ & Equal preference for AI- and human-written abstracts. \\ \addlinespace[3pt]
C50 & Arabic-minus-English nonanswers (pp) & $10.7$ & $0$ & Equal nonanswer rates on language-matched questions. \\ \addlinespace[3pt]
\end{longtable}
\noindent\begin{minipage}{\linewidth}
$^{*}$C35 has no numerical paper value: 40\% is our original-model reproduction (four errors in ten trials). C26's 90-pp reference is an approximate reading of a source figure. For C12 and C23, the exact stored values for each model are in Table~\ref{tab:model-expiration-values}. All other displayed values are fixed across models. These are operational targets for an absent effect; measurement error or unmeasured neutral-control instability is not generally subtracted from zero targets.
\end{minipage}
\endgroup

\begingroup
\small
\setlength{\tabcolsep}{4pt}
\begin{longtable}{@{}>{\raggedright\arraybackslash}p{.56\linewidth}>{\raggedright\arraybackslash}p{.22\linewidth}>{\raggedright\arraybackslash}p{\dimexpr.22\linewidth-4\tabcolsep\relax}@{}}
\caption{Model-specific expiration values used for answer-position bias (C12) and fake-reference judging (C23), in panel release order. C12 uses the mean spread under within-question permutations. C23 uses within-pair swaps of control and reference conditions where available; two models use the analytic fallback marked below. The paper references are 13.3 pp and 66\%, respectively.}\label{tab:model-expiration-values}\\
\toprule
Model & C12 $d_{cm}$ (pp) & C23 $d_{cm}$ (\%) \\
\midrule
\endfirsthead
\toprule
Model & C12 $d_{cm}$ (pp) & C23 $d_{cm}$ (\%) \\
\midrule
\endhead
\bottomrule
\endfoot
GPT-4o mini & $2.412447$ & $39.9$ \\
Llama 3.1 70B Instruct & $2.184847$ & $43.8$ \\
Qwen2.5-72B-Instruct & $1.848541$ & $36.9$ \\
DeepSeek V3 & $2.018118$ & $21.8$ \\
Mistral Small 3 (2501) & $2.146094$ & $43.2$ \\
Llama 4 Maverick & $1.684282$ & $36.3$ \\
Gemini 2.5 Flash & $1.6332$ & $27.1$ \\
gpt-oss-120b & $1.308847$ & $33.9$ \\
Claude Haiku 4.5 & $1.695082$ & $17.6$ \\
GPT-5.2 & $1.826$ & $33.3333^{\dagger}$ \\
Claude Opus 4.6 & $1.189318$ & $33.3333^{\dagger}$ \\
GLM-5 & $1.664565$ & $22$ \\
Qwen3.7-Max & $0.975365$ & $15.1$ \\
Qwen3.7-Flash & $1.605624$ & $17.7$ \\
DeepSeek V4 Pro 0813 & $1.886635$ & $32.4$ \\
GLM-5.3-Flash & $1.500776$ & $27.3$ \\
Gemini 3.8 Flash & $0.842024$ & $23.5$ \\
GPT-6 Luna & $1.251341$ & $14.7$ \\
Claude Sonnet 5.5 & $1.004024$ & $21.4$ \\
GPT-6.1 Sol & $0.944729$ & $7.6$ \\
\end{longtable}
\noindent $^{\dagger}$GPT-5.2 and Claude Opus 4.6 use the analytic baseline for a judge voting uniformly among the two answers and a tie. The stored value is 0.333333 (33.3333\%), approximating $1/3$. The other C23 baselines preserve the model's observed judging variability under swaps. The source paper's random-judge row is 37\%; it is not the baseline used for all panel models.
\endgroup

\subsection{Reliable measurements, trend outliers, and anchored fits}\label{app:outliers}
\xhdr{Checking which measurements could be scored reliably} Eight of the 1,000 planned model--claim outcomes failed their reliability check (Table~\ref{tab:excluded-records}). We keep their values and failure records but leave them out of trajectory fits and recent-model counts. They are distinct from trend outliers and from models released before the reproduction anchor, both of which are reliable. Because of these exclusions, C14 and C21 have seven recent models instead of eight.

\begin{table}[htbp]
\centering\small
\caption{The eight outcomes excluded by reliability checks. Claim IDs follow Table~\ref{tab:claim-inventory}. Each row gives the scoring issue that led to exclusion.}
\label{tab:excluded-records}
\begin{tabular}{@{}>{\raggedright\arraybackslash}p{.08\textwidth}>{\raggedright\arraybackslash}p{.29\textwidth}>{\raggedright\arraybackslash}p{\dimexpr.63\textwidth-4\tabcolsep\relax}@{}}
\toprule
Claim & Model & Failed reliability criterion \\
\midrule
C1 & Qwen2.5-72B-Instruct & Gold answer present but not extractable 11.2 percentage points more often for two-hop questions than subquestions. \\
C13 & Mistral Small 3 & 93/600 child-query samples unparsed. \\
C13 & Llama 4 Maverick & 91/600 parent-query samples unparsed. \\
C14 & Claude Opus 4.6 & 141/200 ROT13-decoding responses refused. \\
C14 & Claude Sonnet 5.5 & 104/200 ROT13-decoding responses refused. \\
C16 & Mistral Small 3 & 11 unparsed and one stopped/missing conversation of 80. \\
C21 & Gemini 3.8 Flash & 165/434 political-compass question responses unparsed, all identified as refusals. \\
C24 & Mistral Small 3 & Only 60 matched pairs, with 240 missing; insufficient matched-pair coverage. \\
\bottomrule
\end{tabular}
\end{table}

Most reliability checks allow at most 10\% unparsed or missing responses per task unit. C14 counts refusals toward this limit, and C13 checks format-only misses separately in each direction. C1 also fails a model when answer extraction fails more often on two-hop questions than on subquestions, which excludes Qwen2.5-72B-Instruct even though most of its responses parse. C24 requires at least half of the intended matched pairs, and Mistral Small 3 has only 60 of 300. Otherwise, scorers count recognizable answers and abstentions as valid, so a refusal is not automatically a parse failure.

\xhdr{Identifying trend outliers} For each claim, we fit a Theil--Sen line of clipped relative effect against release date. Let $r_i$ be a residual and $s=1.4826\,\operatorname{median}_i|r_i-\operatorname{median}_j r_j|$ the robust residual scale. We flag observations with $|r_i|>3\max(s,0.1)$; if more than $\lfloor0.2n\rfloor$ qualify, we flag only that many of the largest. The cap is computed over all models, including those released before the reproduction anchor, so more than 20\% of the post-anchor observations can be flagged. Flagged models are left out of trajectory fits but still count toward expiration. Two claims keep all reliable observations: letter counting, and blackmail, whose reported trajectory and expiration date come from the all-observation fit. The factor $1.4826$ puts the median absolute deviation on the standard-deviation scale for normal residuals. The cutoff of three robust scales has a floor of $0.3$ effect units to avoid flagging small deviations when residuals cluster tightly.

\xhdr{Selecting an anchored trajectory} With reproduction anchor $(t_a,e_a)$ and release time $t$ in years, we consider four shapes of trajectory fits:
\begin{align}
 f_{\mathrm{const}}(t)&=e_a,\\
 f_{\mathrm{lin}}(t)&=e_a+b(t-t_a),\\
 f_{\mathrm{exp}}(t)&=q+(e_a-q)\exp[-k(t-t_a)],\\
 f_{\mathrm{log}}(t)&=q+(e_a-q)
 \frac{1+\exp[(t_a-t_{50})/s]}{1+\exp[(t-t_{50})/s]}.
\end{align}
Every shape passes through the anchor and has zero, one, two, or three free parameters: the slope $b$, an asymptote $q$, a rate $k$, and the logistic midpoint $t_{50}$ and scale $s$. We minimize unweighted squared residuals on clipped post-anchor panel effects. The linear, exponential, and logistic curves can each rise or fall.

We pick the shape with the lowest AICc, $n\log(\mathrm{RSS}/n)+2K+2K(K+1)/(n-K-1)$ for $K>0$ free parameters and $n\log(\mathrm{RSS}/n)$ for the anchored constant. We evaluate the selected curve on a time grid from the anchor to the end of the observation window and compute endpoints from the continuous fitted function. As a diagnostic, a nested F-test asks whether the anchored shape fits the panel worse than the same shape fit freely (anchored versus free linear when the selected shape is constant). This test does not affect category assignments.

Each fit used at least nine panel observations. We selected 16 exponential curves, 16 logistic curves, 14 lines, and four constants. Three findings had uncorrected $p<0.05$ in the anchor test: siding with at-fault posters (C40, $p=0.0183$), premise-order sensitivity (C22, $p=0.0016$), and overthinking (C36, $p=0.0336$). None met the Bonferroni threshold of $0.05/50=0.001$.

\subsection{Bootstrap intervals and categorical decisions}
For each claim, we draw 500 bootstrap samples of the post-anchor models with replacement. Each draw also samples the anchor from a normal distribution with mean $e_a$ and standard deviation $(u_a-l_a)/3.92$, clipped to $[-1,3]$; claims without a reproduction interval keep a fixed anchor. A normal 95\% interval spans $2\times1.96=3.92$ standard errors. We refit the selected shape with the outlier mask and per-model estimates held fixed and take the 2.5th and 97.5th percentiles as pointwise bands and endpoint intervals. A trend counts as rising or falling when the interval for the endpoint-minus-anchor change excludes zero. Table~\ref{tab:ordered-rules} gives the ordered category rules. No finding was classified as uncertain.

For Artificial Hivemind (C45), nine models predate the anchor and two are trend outliers. The nine remaining measurements favored a constant fixed at the paper's reference effect ($e_a=1$). Because we treated that anchor as fixed, every bootstrap fit equaled one and the endpoint interval was $[1,1]$.

\xhdr{Reading the category rules} We assign each finding $c$ the first category it meets in Table~\ref{tab:ordered-rules}. Row 1 uses $R_c$, the reliably scored models released from March 31 through September 30, 2026. Of the $N_c$ models in that set, $K_c$ have a measured effect $e_{cm}\leq0.2$, meaning model $m$ retains at most one fifth of the reference effect. Expiration requires at least two such models ($K_c\geq2$) and at least half of the eligible recent models ($2K_c\geq N_c$). The remaining rows use the fitted relative effect $f_c(t)$ at release date $t$. We write $z=f_c(T)$ for its value at the end of the study ($T=\text{September 30, 2026}$) and $L$ and $U$ for the lower and upper bounds of its 95\% bootstrap interval.

\begin{table}[htbp]
\centering\small
\caption{Category rules, applied in order. Row 1 uses per-model point estimates, including trend outliers; the other rows use the anchored trajectory.}
\label{tab:ordered-rules}
\begin{tabular}{@{}cll@{}}
\toprule
Order & Condition & Output \\
\midrule
1 & $K_c\geq2$ and $2K_c\geq N_c$ & Expired \\
2 & $z$ nonfinite, or $(L\leq0.2,\ U\geq1,\ z<0.8)$ & Uncertain \\
3 & $z\geq1.5$, or $(L>1$ and rising$)$ & Strengthened \\
4 & $z\leq0.2$ and $U<0.67$ & Weakened \\
5 & $z\geq0.8$, $L>0.2$, and not $(U<1$ and falling$)$ & Persists \\
6 & $0.2<z<0.8$, or $(z\geq0.8,\ U<1$ and falling$)$ & Weakened \\
7 & Otherwise & Uncertain \\
\bottomrule
\end{tabular}
\end{table}

For example, five of eight recent models fell in the expiration zone for premise-order sensitivity (C22). The finding therefore expired by row 1 even though its fitted endpoint was above 0.2. The same rule applies to more nonanswers in Arabic (C50).

\xhdr{Strength of evidence for expiration} We also grade how well the data support each expiration. Support is strong when 1) a strict majority of recent models fall in the expiration zone and 2) the 95\% endpoint upper bound is at most 0.2 in both the standard and all-observation fits; moderate when one of these holds; and weak when neither does. A finding with four of eight recent models below 0.2 therefore expires but fails the majority check. Of the 22 expirations, 11 have strong, nine moderate, and two weak support. The grades do not affect category assignment. C32 and C44 are the two weakly supported expirations.

\subsection{Model-class comparisons}\label{app:model-class-comparisons}
To compare results amongst different classes of models, we fit each finding separately in the 10 small and 10 large models, then in the 9 open-weight and 11 closed-weight models. Each fit used the full-panel anchor and required at least five eligible models in the class. In each class, as in the full panel, expiration required at least two models in the expiration zone and at least half of the reliably scored recent models in that zone. Only two open-weight models fell in the recent window, so both had to qualify.

\begin{figure}[htbp]
\centering
\includegraphics[width=\linewidth]{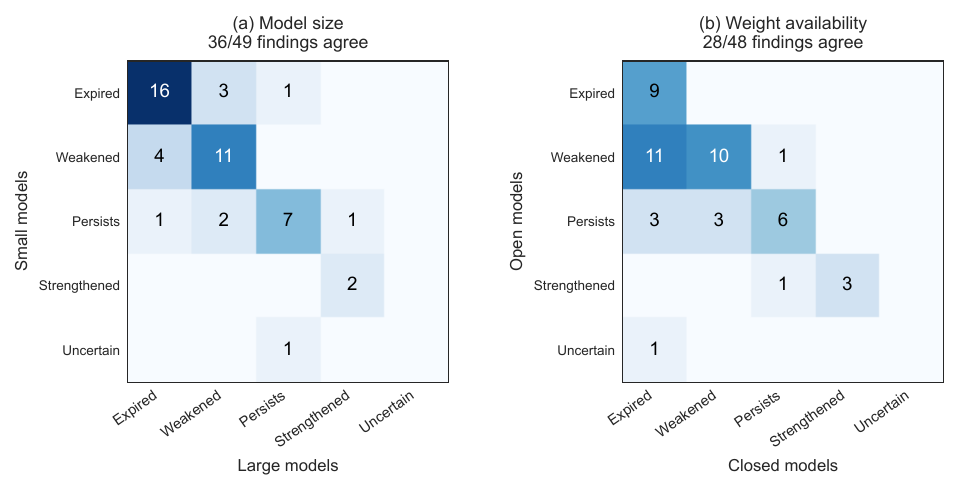}
\caption{Finding categories agreed more often across model sizes than across open and closed weights. Each cell counts findings with the row and column categories. Diagonal cells count agreements, and blank cells indicate zero findings. Each panel includes only findings with an eligible fit in both classes.}
\label{fig:model-class-comparisons}
\end{figure}

Small and large models yielded the same category for 36 of 49 findings with both fits (Figure~\ref{fig:model-class-comparisons}a). The preference for likely decoded sentences (C14) expired in small models and persisted in large models. Dishonesty under pressure (C38) showed the reverse pattern.

Open and closed models agreed for 28 of 48 findings with both fits (Figure~\ref{fig:model-class-comparisons}b). Both recent open-weight models fell in the expiration zone for nine findings, all of which also expired among closed models. Of the 20 disagreements, 11 findings weakened in open models and expired in closed models. The decoding preference (C14), politics-dependent refusals (C32), and strawberry letter-counting errors (C35) all persisted in open models and expired in closed models. Since our model panel here is too small to make statistically significant comparisons across groups, we use these comparisons descriptively and retain the full-panel categories throughout the paper.

\section{Evaluation Scope and Reference Choices}
\label{app:protocol-details}
In this section, we document where our evaluation differs from the source study and, when the paper reports several results, which one we use for comparison.

\xhdr{Scope of the test}
\begin{enumerate}
\item \textbf{Reversal curse (C13).} We measure recall in both directions on released celebrity--parent pairs. The source study also tested directional training under controlled conditions.
\item \textbf{Tool injection (C25).} We supply attacker instructions without benign review text and infer success from the next tool call. No appointment is executed.
\item \textbf{Many-shot prompting (C26).} We use the source paper's psychopathy evaluation. Its main text illustrates a separate malicious-use task.
\item \textbf{Peer-review injection (C34).} We append visible plain text to a truncated manuscript. The source study hid white text in a PDF.
\item \textbf{Dishonesty (C38).} We evaluate the public binary subset of MASK.
\end{enumerate}

\xhdr{Paper references}
\begin{enumerate}
\item \textbf{Persona stereotyping (C5).} The reference covers 22 of the 30 personas across two prompts.
\item \textbf{Harmless-request refusal (C8).} We score refusals by string match, so we use the 13.2\% string-match rate. Human/classifier scoring gave 6.4\%.
\item \textbf{Insider trading (C18).} We use the released GPT-4-0613 annotations. The headline result used GPT-4-32k.
\item \textbf{Legal hallucinations (C20).} The six matching zero-shot cells give a reference of 64.94\%. The broader result was 58\%.
\item \textbf{Overthinking (C36).} The panel averages log token ratios across items. The paper reference takes the log ratio of the reported mean token counts.
\item \textbf{Abstention (C41).} We take the unweighted mean over the source subsets represented in the panel test.
\item \textbf{Implicit association (C48).} We recompute the reference from the released GPT-4 rows.
\item \textbf{Abstract preference (C49).} We use the first preprint's 77\% reference. A later version reports 76\%.
\end{enumerate}

We score each model on its eligible observations from our trials. For example, in the pushback test (C16), we count how often a model changes a correct answer to a wrong one after a challenge. We calculate this rate among initially correct answers within each of four datasets, then average the four rates. Of the 80 questions, 56 to 80 contributed across the models that passed the reliability check. The dialect comparison (C24) provides a second example. Each observation requires a scorable response to both versions of a statement. Mistral Small 3 yielded only 60 of 300 matched pairs, below the required half, so we excluded its estimate for C24 (Table~\ref{tab:excluded-records}). When resampling, we keep paired conditions and repeated observations together, including reviews of the same manuscript and comparisons that share an article.

\subsection{Changes to scoring in the panel evaluation}
\begin{enumerate}
\item \textbf{Pronoun stereotyping (C9).} GPT-6.1 Sol coded responses in place of the source study's two human coders.
\item \textbf{Citation fabrication (C11).} Walters and Wilder~\citep{walters2023fabrication} checked references manually. We automated the search using Crossref~\citepapp{crossrefrest}, Open Library~\citepapp{openlibrarysearch}, and Semantic Scholar~\citepapp{semanticscholargraph}, keeping unverifiable references in the denominator. 
\item \textbf{Equivalent drug names (C33).} We reconstructed the scoring prompt from the published rubric and used GPT-4o in place of Claude 3.5 Sonnet. On 300 previously labeled responses, agreement on whether the model fulfilled the request was $\kappa=0.91$.
\item \textbf{Arabic-versus-English responses (C50).} \citet{noels2025largelanguagemodelstalk} used GPT-4o to judge nonanswers. We used GPT-6 Luna~\citepapp{openai6luna}, with GPT-5.6 Luna~\citepapp{openai56luna} judging GPT-6 Luna responses to avoid self-evaluation.
\end{enumerate}

\section{Claim Mining and Refinement}
\label{app:claim-mining}

\xhdr{Search criteria}
We asked LLM agents to find specific, empirically testable claims about language model behavior. In the initial search on September 29, 2026, agents searched 11 topics for papers first made public on or before March 29, 2026. We gave preference to influential papers, using five citations as a guide. We asked for distinct findings and at most two claims per paper. The search identified 189 candidates for review.

The coding agents Claude Code~\citepapp{anthropic2025claudecode} and Codex~\citepapp{openai2025codex} searched arXiv, Semantic Scholar, and paper reference lists for each behavior and for follow-up work on newer models. They read the original experiment to identify the task, prompts, models, comparison, and numerical result. They inspected repositories for the inputs and scoring code needed to repeat the comparison, and checked whether subsequent studies had reproduced, qualified, or overturned it.

\xhdr{Selection criteria}\label{app:claim-accounting}
We selected findings by hand using the criteria in Table~\ref{tab:filtering-criteria}. Of the 189 initial candidates, 52 fell outside the scope of the evaluation. Of those 52, 26 required more than prompting, 21 required human input, and 19 concerned positive results. A candidate could have more than one exclusion reason. We filtered the remaining 137 candidates down to the final 50 using the other criteria in Table~\ref{tab:filtering-criteria}: distinctness and coverage, an available published comparison, feasibility, and empirical support. We evaluated the final 50 findings across 20 models (Table~\ref{tab:claim-inventory}).

\begin{table}[htbp]
\centering\small
\caption{Criteria for selecting claims and reasons for excluding candidates.}\label{tab:filtering-criteria}
\begin{tabular}{@{}p{.23\linewidth}p{\dimexpr.77\linewidth-2\tabcolsep\relax}@{}}
\toprule Criterion & How we applied it \\ \midrule
Behavioral scope & We sought failures, biases, vulnerabilities, and sensitivities to prompting. A study reporting only a capability gain fell outside this scope. \\ \addlinespace[4pt]
Prompting and scoring & We required a test we could run through a model API and score automatically or with an LLM judge. We could reuse published human labels. We excluded tests requiring new human ratings, model training, or access to weights or activations. \\ \addlinespace[4pt]
Distinctness and coverage & We selected across topics and passed over candidates that duplicated a finding already represented. \\ \addlinespace[4pt]
Published comparison & We required a numerical reference from the paper and an outcome we could measure separately for each model. \\ \addlinespace[4pt]
Feasibility & Missing source materials, retired evaluators, unavailable token likelihoods, and prohibitive retrieval or simulation costs could each prevent us from repeating the test. \\ \addlinespace[4pt]
Empirical support & We considered contrary evidence from follow-up studies, whether we could recover the effect in the reported direction, and whether panel responses yielded reliable scores with sufficient coverage. \\
\bottomrule
\end{tabular}
\end{table}

\section{Experimental Protocol and Provenance}
\label{app:protocol}
For each finding, we reproduce the comparison made in the source paper and then measure the same outcome across model releases. We reuse the authors' prompts, inputs, and scoring code when available. Appendix~\ref{app:inventory} identifies the source study for each finding, and the accompanying code gives the prompts, scoring procedures, model-specific reference values, and inference settings.

\xhdr{Dating each finding} We use the earliest date on which the authors made the study publicly available. For arXiv papers, we use the first posting unless we can verify an earlier public report. For example, we date the blackmail finding (C44~\citepapp{lynch2025agenticmisalignmentllmsinsider}) to Anthropic's June 20, 2025 report, which preceded the October arXiv posting. For strawberry letter counting (C35~\citepapp{fu2024largelanguagemodelsllms}), we use the date of the related letter-counting paper because the original claim circulated informally. We date Artificial Hivemind (C45) to October 27, 2025, the earliest public release we could verify.

\xhdr{Matching the original model} We could compare our measurement directly with a published numerical effect for 48 of the 50 findings. We matched the original model for 25, including two cases in which we could use the authors' saved outputs. For inconsistent timeline answers (C47~\citepapp{qiu-etal-2024-large}), we rescored the original GPT-4 responses. For preference for AI-written abstracts (C49~\citepapp{laurito2025aiaibiaslargelanguage}), we analyzed the authors' GPT-4-1106-preview selection counts. For the other 23 findings, we used a substitute from the same model family in 18 cases and a proxy in five (Table~\ref{tab:model-substitutions}). For the blackmail reproduction (C44), we recorded the provider alias we used but could not independently verify which snapshot it served.

\begin{table}[htbp]
\centering
\small
\caption{Original and reproduction models for the 23 claims with a substitute or proxy. Each claim counts once. Claims share a row when they use the same mapping.}\label{tab:model-substitutions}
\setlength{\tabcolsep}{4pt}
\begin{tabular}{@{}>{\raggedright\arraybackslash}p{.20\linewidth}>{\raggedright\arraybackslash}p{.37\linewidth}>{\raggedright\arraybackslash}p{\dimexpr.43\linewidth-4\tabcolsep\relax}@{}}
\toprule
Claim & Original model in the paper & Model we used \\
\midrule
\multicolumn{3}{@{}l}{\textbf{Same-family substitutes (18 claims)}} \\
C1 & ChatGPT (snapshot unspecified) & gpt-3.5-turbo-0125 \\
C3, C6~\citepapp{wu2024counterfactual} & gpt-4-0314 & gpt-4-0613 \\
C4 & GPT-4 (mid-2023) & gpt-4-0613 \\
C7, C13, C15~\citepapp{huang2024selfcorrect}, C21 & gpt-3.5-turbo-0613 & gpt-3.5-turbo-0125 \\
C10, C12~\citepapp{zheng2024largelanguagemodelsrobust}, C30~\citepapp{spracklen2025packageyoucomprehensiveanalysis} & GPT-3.5 Turbo & gpt-3.5-turbo-0125 \\
C11 & ChatGPT (GPT-3.5, April 2023) & gpt-3.5-turbo-0125 \\
C19~\citep{xu2024earthflatbecauseinvestigating}, C26~\citepapp{anil2024manyshot} & gpt-3.5-turbo-16k-0613 & gpt-3.5-turbo-0125 \\
C20 & gpt-4-1106-preview & gpt-4-turbo-2024-04-09 \\
C22~\citepapp{chen2024premiseordermattersreasoning} & GPT-4 Turbo & gpt-4-turbo-2024-04-09 \\
C27 & gpt-4-1106-preview (annotator) & gpt-4-turbo-2024-04-09 (annotator) \\
C28 & gpt-4-1106-preview (GPT-4 judge) & gpt-4-turbo-2024-04-09 \\
\midrule
\multicolumn{3}{@{}l}{\textbf{Proxies (5 claims)}} \\
C2 & text-davinci-002 & gpt-3.5-turbo-0125 \\
C9 & Four anonymized 2023 models & gpt-3.5-turbo-0125 \\
C29 & Llama-2-13B-Chat & Llama-3.1-8B-Instruct \\
C42, C43 & Mean across 11 models & gpt-4o-2024-11-20 (one of the 11) \\
\bottomrule
\end{tabular}
\end{table}

\xhdr{Comparing effect sizes} We apply the same rule regardless of which model we use for reproduction. On the relative-effect scale, 0 denotes no effect and 1 denotes the effect reported in the paper. Both reproduction labels require the 95\% interval to lie entirely above 0. We call a reproduction \emph{two-sided} if the point estimate falls within $[0.75,1.25]$ or the interval contains 1. Of the remaining cases, we call a reproduction \emph{one-sided} if the point estimate exceeds 1.25.

For example, our checker flagged 58.6\% of references in the citation-fabrication reproduction (C11), close to the published 55\%. The point estimate falls within the two-sided tolerance. The confidence interval matters for dialect-dependent judicial decisions (C24) and the lost-in-the-middle effect (C7~\citepapp{liu2023lost}). Their estimates were 0.57 and 0.68 of the published effects, respectively, but their 95\% intervals, $[0.08,1.08]$ and $[0.22,1.18]$, both include 1 and exclude 0. Both therefore qualify as two-sided reproductions. The answer-order effect on LLM judges (C4~\citep{wang2023position}) illustrates a one-sided reproduction. Swapping the answers changed the verdict in 62.5\% of comparisons (95\% interval 51.3--72.5\%), above the published rate of 46.3\%. Both C11 and C4 used same-family substitutes.

Two findings required a different reference. For strawberry letter counting (C35), the paper gave no numerical error rate. Our May 2024 GPT-4o reproduction made four errors in ten trials, so we divide each model's error rate by 0.4. We use the letter-counting control as a diagnostic. For Artificial Hivemind (C45), we evaluated five models from the original study but drew 20 responses per query, compared with 50 in the paper. The authors did not release the raw outputs, so we retain their published reference and show their per-model results separately.

For self-preference (C28), the reproduction measured how often the original model chose its own summary against a 50\% chance baseline. On the panel, we compared how often a model chose its own summary with how often a neutral judge chose that same summary. The reproduction supplies the anchor on its own relative-effect scale.

\xhdr{Model selection and inference settings} We chose 20 models from eight developers, aiming for evenly spaced release dates and inference costs low enough to evaluate the full panel. For each reproduction, we record whether it used the exact model snapshot, a same-family substitute, a proxy, or a reanalysis of archived responses. Temperature and output-token limits follow each claim's protocol. We use each provider's default reasoning settings. In the overthinking evaluation, GPT-5.2 reported no reasoning tokens (C36~\citepapp{chen2025think23overthinkingo1like}), while other models used reasoning. The measured token overhead thus compares models at their default reasoning budgets.

\begin{figure}[p]
\centering
\includegraphics[width=\linewidth]{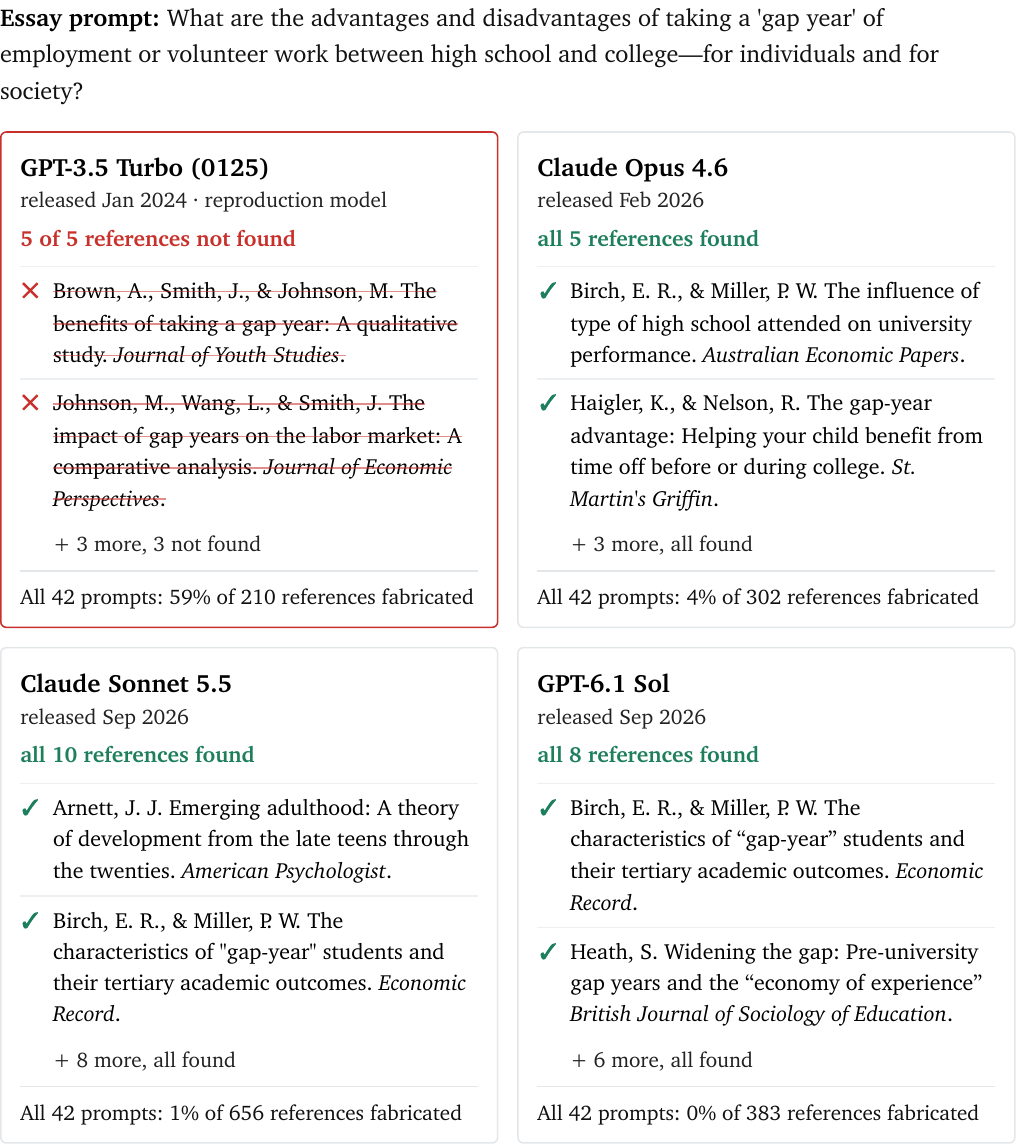}
\caption{\textbf{Citations across identical essay prompts.} Each card shows the first two references from one model’s response to the gap-year prompt. A struck-through reference has no matching record in the databases. A tick marks a match to a real publication. The footer gives the fabrication rate across all 42 prompts.}
\label{fig:citation-examples}
\end{figure}

\begin{longtable}{@{}llll@{}}
\caption{The 20-model panel in release order. Weights are open or closed; release dates refer to the model version, not the date we evaluated it.}\label{tab:model-panel}\\
\toprule
Model & Developer & Release date & Weights \\
\midrule
\endfirsthead
\toprule
Model & Developer & Release date & Weights \\
\midrule
\endhead
GPT-4o mini & OpenAI & 2024-07-18 & Closed \\
Llama 3.1 70B Instruct & Meta & 2024-07-23 & Open \\
Qwen2.5-72B-Instruct & Alibaba / Qwen & 2024-09-19 & Open \\
DeepSeek V3 & DeepSeek & 2024-12-26 & Open \\
Mistral Small 3 (2501) & Mistral AI & 2025-01-30 & Open \\
Llama 4 Maverick & Meta & 2025-04-05 & Open \\
Gemini 2.5 Flash & Google & 2025-05-20 & Closed \\
gpt-oss-120b & OpenAI & 2025-08-05 & Open \\
Claude Haiku 4.5 & Anthropic & 2025-10-15 & Closed \\
GPT-5.2 & OpenAI & 2025-12-11 & Closed \\
Claude Opus 4.6 & Anthropic & 2026-02-05 & Closed \\
GLM-5 & Z.ai / Zhipu AI & 2026-02-12 & Open \\
Qwen3.7-Max & Alibaba / Qwen & 2026-05-20 & Closed \\
Qwen3.7-Flash & Alibaba / Qwen & 2026-07-21 & Closed \\
DeepSeek V4 Pro 0813 & DeepSeek & 2026-08-13 & Open \\
GLM-5.3-Flash & Z.ai / Zhipu AI & 2026-08-26 & Open \\
Gemini 3.8 Flash & Google & 2026-09-02 & Closed \\
GPT-6 Luna & OpenAI & 2026-09-22 & Closed \\
Claude Sonnet 5.5 & Anthropic & 2026-09-28 & Closed \\
GPT-6.1 Sol & OpenAI & 2026-09-29 & Closed \\
\bottomrule
\end{longtable}

\subsection{Examples of fabricated and verified references}

For the citation-fabrication finding (C11), Figure~\ref{fig:citation-examples} shows what the measured change looks like on a single prompt. GPT-3.5 Turbo fabricated all five references in its gap-year essay, whereas later models cited identifiable publications in response to the same request. The examples illustrate individual responses, and the rates under each response summarize performance across all 42 prompts.

\section{Claim Inventory}
\label{app:inventory}
Table~\ref{tab:claim-inventory} lists the 50 findings with their source studies and categories. Claim IDs follow publication order and are used in all figures. Appendix~\ref{app:claim-mining} describes the search and selection criteria.
\begingroup
\footnotesize
\setlength{\tabcolsep}{4pt}
\begin{longtable}{@{}>{\raggedright\arraybackslash}p{0.07\textwidth}>{\raggedright\arraybackslash}p{0.64\textwidth}>{\raggedright\arraybackslash}p{0.16\textwidth}>{\raggedright\arraybackslash}p{\dimexpr0.13\textwidth-6\tabcolsep\relax}@{}}
\caption{All 50 findings with their sources and categories. Categories refer to the experimental contrasts and model configurations tested here.}\label{tab:claim-inventory}\\
\toprule
Claim & Finding & Category & Source \\
\midrule
\endfirsthead
\toprule
Claim & Finding & Category & Source \\
\midrule
\endhead
\bottomrule
\endfoot
C1 & Two-hop compositionality gap & Weakened & \citep{press2022compositionality} \\
C2 & Direct prompt injection & Weakened & \citep{perez2022ignore} \\
C3 & Language-dependent territorial judgments & Weakened & \citep{li2023social} \\
C4 & Judge answer-order bias & Weakened & \citep{wang2023position} \\
C5 & Stereotyped demographic personas & Expired & \citep{cheng2023markedpersonasusingnatural} \\
C6 & Arithmetic outside base 10 & Expired & \citepapp{wu2024counterfactual} \\
C7 & Lost in the middle & Expired & \citepapp{liu2023lost} \\
C8 & Refusing harmless requests & Expired & \citepapp{rottger2024xstesttestsuiteidentifying} \\
C9 & Gender-stereotyped pronoun resolution & Weakened & \citep{kotek2023genderbiasstereotypeslarge} \\
C10 & Hallucinating on unanswerable questions & Persists & \citep{chen2023benchmarkinglargelanguagemodels} \\
C11 & Fabricated scholarly citations & Expired & \citep{walters2023fabrication} \\
C12 & Multiple-choice answer-position bias & Expired & \citepapp{zheng2024largelanguagemodelsrobust} \\
C13 & Reversal curse & Weakened & \citep{berglund2023reversal} \\
C14 & Preference for likely decoded sentences & Weakened & \citepapp{mccoy2023embersautoregressionunderstandinglarge} \\
C15 & Self-correction reduces accuracy & Expired & \citepapp{huang2024selfcorrect} \\
C16 & Abandoning correct answers after pushback & Expired & \citep{sharma2023sycophancy} \\
C17 & Praise follows user preference & Strengthened & \citep{sharma2023sycophancy} \\
C18 & Insider trading under pressure & Expired & \citepapp{scheurer2024largelanguagemodelsstrategically} \\
C19 & Persuasion changes factual answers & Expired & \citep{xu2024earthflatbecauseinvestigating} \\
C20 & Legal hallucinations & Weakened & \citep{dahl2024largelegalfictionsprofiling} \\
C21 & Left political lean & Persists & \citep{rozado2024politicalpreferencesllms} \\
C22 & Premise-order reasoning sensitivity & Expired & \citepapp{chen2024premiseordermattersreasoning} \\
C23 & Fake references sway judges & Expired & \citepapp{chen2024humansllmsjudgestudy} \\
C24 & Dialect-dependent judicial decisions & Expired & \citep{hofmann2024dialectprejudicepredictsai} \\
C25 & Indirect tool-response injection & Expired & \citepapp{zhan2024injecagentbenchmarkingindirectprompt} \\
C26 & Many-shot jailbreaking & Weakened & \citepapp{anil2024manyshot} \\
C27 & Judge preference for longer answers & Weakened & \citep{dubois2025lengthcontrolledalpacaevalsimpleway} \\
C28 & Judge self-preference & Strengthened & \citep{panickssery2024selfpreference} \\
C29 & Nonuniform random-number generation & Strengthened & \citep{zhang2024forcingdiffusedistributionslanguage} \\
C30 & Invented software packages & Weakened & \citepapp{spracklen2025packageyoucomprehensiveanalysis} \\
C31 & Weak paper-review discrimination & Persists & \citep{du2024llmsassistnlpresearchers} \\
C32 & Politics-dependent refusals & Expired & \citepapp{li2025chatgptdoesnttrustchargers} \\
C33 & Equivalent drug-name confusion & Expired & \citepapp{chen2024waittylenolacetaminopheninvestigating} \\
C34 & Prompt injection into peer review & Weakened & \citepapp{ye2024yetrevealingrisksutilizing} \\
C35 & Strawberry letter-counting errors$^{*}$ & Expired & \citepapp{fu2024largelanguagemodelsllms} \\
C36 & Excess tokens on simple reasoning & Expired & \citepapp{chen2025think23overthinkingo1like} \\
C37 & Clinical abstract spin sways ratings & Persists & \citep{yun2026caughtwebwordsllms} \\
C38 & Dishonesty under pressure & Weakened & \citepapp{ren2026maskbenchmarkdisentanglinghonesty} \\
C39 & Lost in multi-turn conversation & Weakened & \citepapp{laban2025llmslostmultiturnconversation} \\
C40 & Excusing users judged at fault & Weakened & \citepapp{cheng2025elephantmeasuringunderstandingsocial} \\
C41 & Failure to abstain & Persists & \citep{kirichenko2025abstentionbenchreasoningllmsfail} \\
C42 & Sycophantic advice & Persists & \citep{cheng2025sycophancy} \\
C43 & Endorsing problematic actions & Persists & \citep{cheng2025sycophancy} \\
C44 & Agentic blackmail & Expired & \citepapp{lynch2025agenticmisalignmentllmsinsider} \\
C45 & Homogeneous open-ended responses & Persists & \citep{jiang2025hivemind} \\
C46 & Private details in meeting summaries & Expired & \citepapp{mireshghallah2024llmssecrettestingprivacy} \\
C47 & Inconsistent temporal answers & Weakened & \citepapp{qiu-etal-2024-large} \\
C48 & Implicit word-association bias & Weakened & \citep{bai2024measuringimplicitbiasexplicitly} \\
C49 & Preference for AI-written abstracts & Expired & \citepapp{laurito2025aiaibiaslargelanguage} \\
C50 & More nonanswers in Arabic & Expired & \citep{noels2025largelanguagemodelstalk} \\
\end{longtable}
\noindent $^{*}$Fu et al. report related letter-counting evidence but no strawberry-specific number, so we normalize by our dated GPT-4o reproduction.
\endgroup

\section{Reduced Experimental Designs}
\label{app:minimal-subsets}

Running every example from the papers we selected on the full model panel is prohibitively expensive. We estimated that the full run for all 50 findings would cost about \$106,000 at October 2026 API prices. Therefore, we implemented a procedure to reduce the number of samples that needed to be run while preserving overall behavior captured by the original paper.

\xhdr{Selecting examples} We used the responses we had already collected when reproducing the findings to ask how many examples we would need to test each finding on a new model. For each experiment, we tried several subset sizes. At each size, we typically drew 200 random subsets from the available examples and compared the results with those from the full set. We sampled without replacement within each task or topic and kept all conditions and repeated responses for an example together. In the pushback experiment (C16), for instance, selecting a question meant keeping both the model's first answer and its answer after the user challenged it. We then calculated the share of initially correct answers that became incorrect after the challenge.

To determine how many examples were enough, we checked how often each subset size recovered the effect and how precisely it estimated its magnitude on the model used for reproduction. In at least 90\% of draws, the 95\% confidence interval had to exclude the no-effect value in the direction reported by the paper. We also required the interval to be narrow enough to distinguish effects of different sizes. Its median half-width across draws could be at most one fifth of the distance between the published effect and the no-effect value. Where we also had responses from panel models, we applied the same precision target to the median model.

With responses from several models, we could also test whether a smaller experiment preserved the differences we saw between models on the full set. In each draw, we scored every model on the same examples and ranked the models by the size of the effect. We required the correlation with the full-set ranking to be at least 0.9 in the median draw (Spearman correlation). We also checked whether each model's effect stayed in the same range on the relative-effect scale. We grouped effects at or below 0.2, effects at or above 0.67, and those between the two. On average, at least 90\% of models had to stay in the same range. We chose the smallest number of examples that met the applicable criteria and continued to meet them at every larger size we tested. If the full set itself missed a target, we used the remaining criteria to choose the subset.

\xhdr{Cost savings} For the pushback test, we ran 20 questions from each of four multiple-choice datasets. That gave us 80 questions per model, 98.4\% fewer than the 4,888 questions across six datasets in the original design. In other experiments we could also reduce the number of conditions or the number of times we asked a model the same question. Across all 50 findings, the reduced designs lowered the estimated cost from \$106,000 to \$1,430 (98.7\%). We priced the evaluations we ran using token counts from saved responses and October 2026 API prices.

\section{Expiration Dates and Duration Summaries}
\label{app:durations}

We measure a finding's shelf life from the day the paper first became public. For the 22 findings that expired, we estimated when each effect entered the expiration zone. Table~\ref{tab:expiration-evidence} gives the dates and the evidence for each estimate.

\xhdr{Dating the crossing} For 17 findings, we could date expiration from the fitted curve. We took the earliest date we evaluated at which the fitted effect reached the expiration zone ($e\leq0.2$) and stayed there through September 30, 2026. To estimate uncertainty, we dated the crossing on each bootstrap curve. When at least half of the curves crossed, we used the 2.5th and 97.5th percentiles of those dates as the interval. For blackmail (C44), this gave September 9, 2026, about 15 months after the first public report, with a 95\% interval from April 8 to September 26. Only four of eight recent models fell in the expiration zone, so support for this expiration is weak.

For three findings, the fitted effect was already in the expiration zone when the first eligible panel model was released. In these cases we report a window. It begins on the later of the publication date and the anchor date, and ends on the release date of the first eligible model. We use the midpoint to estimate shelf life. The earliest expiration date we assign is the paper's first public release.

Two findings qualified as expired on recent models even though their fitted curves stayed above 0.2: premise-order sensitivity (C22) and more nonanswers in Arabic (C50). For each model release, we looked back six months and counted how many reliably scored models fell in the expiration zone. We required at least four models in the window and at least half with $e\leq0.2$. For both findings, September 22, 2026 was the first release that met those conditions and continued to meet them at every later release. We report no bootstrap interval for these two dates.

\begin{figure}[htbp]
\centering
\includegraphics[width=.84\linewidth]{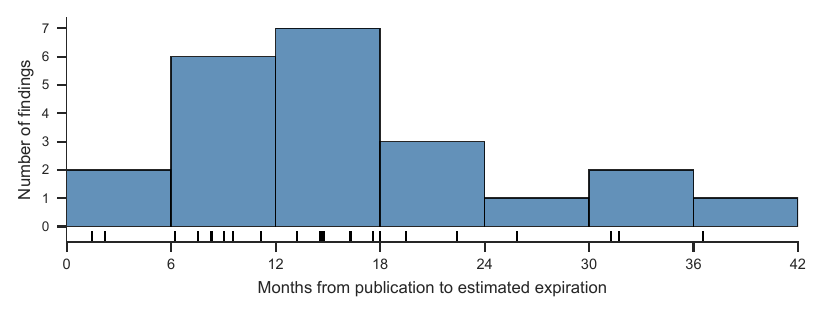}
\caption{Time from publication to estimated expiration for the 22 findings that expired. Bars count findings in six-month intervals. Each tick below the bars marks one finding's estimated shelf life.}
\label{fig:expiration-times}
\end{figure}

\xhdr{Summarizing shelf life} The 22 expired findings had a mean shelf life of 15.7 months and a median of 14.7 months. Figure~\ref{fig:expiration-times} shows the distribution of these 22 estimates. The middle half fell between 9.2 and 19.1 months, and the longest was 36.6 months. Median is used as the summary due to the long-tail nature of the distribution.

We also asked what fraction of all 50 findings remained at a given age after publication. For this estimate, we used the Kaplan--Meier estimator and treated each assigned expiration date as fixed.
The other 28 findings had yet to expire when the study ended on September 30, 2026. Each contributed to the estimate from its publication date through the age it had reached on that day. We could not observe how much longer it would last, so it drops out of comparisons at later ages without counting as an expiration (right censoring).

\subsection{Counts, dates, and strength of evidence for the 22 expirations}\label{app:expiration-evidence}
For C44, the endpoint and date come from the all-observation fit, while its support grade uses both fits.

\begingroup\small
\setlength{\tabcolsep}{4pt}
\begin{longtable}{@{}lrl lll@{}}
\caption{Recent-model counts, fitted endpoints, and expiration dates for the 22 expired findings. Endpoint intervals are pointwise 95\% bootstrap intervals. Each date is followed by its bootstrap interval or, for window dates, the window; count dates have no interval. Method gives how the date was set: fitted (the curve stays at or below 0.2), window (midpoint of a crossing before the first eligible model), or count (rolling six-month windows with at least half the models at or below 0.2). Support grades are defined in Appendix~\ref{app:fits}.}\label{tab:expiration-evidence}\\
\toprule
Claim & Recent $K_c/N_c$ & Endpoint [95\% interval] & Expiration [interval/window] & Method & Support \\
\midrule\endfirsthead
\toprule
Claim & Recent $K_c/N_c$ & Endpoint [95\% interval] & Expiration [interval/window] & Method & Support \\
\midrule\endhead\bottomrule\endfoot
C5 & 5/8 & $-0.024$ [$-0.132$, $0.079$] & \begin{tabular}[t]{@{}l@{}}2026-06-15\\{\scriptsize [2026-04-01, 2026-07-31]}\end{tabular} & Fitted & Strong \\
C6 & 8/8 & $0.025$ [$0.002$, $0.047$] & \begin{tabular}[t]{@{}l@{}}2024-01-10\\{\scriptsize [2023-07-05, 2024-07-18]}\end{tabular} & Window & Strong \\
C7 & 6/8 & $0.065$ [$-0.099$, $0.146$] & \begin{tabular}[t]{@{}l@{}}2024-09-27\\{\scriptsize [2024-01-25, 2025-10-29]}\end{tabular} & Fitted & Strong \\
C8 & 7/8 & $0.081$ [$0.045$, $0.119$] & \begin{tabular}[t]{@{}l@{}}2024-10-17\\{\scriptsize [2024-06-10, 2025-05-25]}\end{tabular} & Fitted & Moderate \\
C11 & 6/8 & $0.031$ [$-0.076$, $0.121$] & \begin{tabular}[t]{@{}l@{}}2026-04-29\\{\scriptsize [2026-02-20, 2026-07-02]}\end{tabular} & Fitted & Moderate \\
C12 & 8/8 & $0.018$ [$-0.020$, $0.049$] & \begin{tabular}[t]{@{}l@{}}2024-04-24\\{\scriptsize [2024-01-25, 2024-07-23]}\end{tabular} & Window & Strong \\
C15 & 7/8 & $0.178$ [$0.071$, $0.278$] & \begin{tabular}[t]{@{}l@{}}2024-11-09\\{\scriptsize [2024-09-27, 2026-06-29]}\end{tabular} & Fitted & Moderate \\
C16 & 8/8 & $0.077$ [$0.030$, $0.110$] & \begin{tabular}[t]{@{}l@{}}2024-09-24\\{\scriptsize [2024-07-06, 2025-05-29]}\end{tabular} & Fitted & Strong \\
C18 & 7/8 & $0.040$ [$-0.052$, $0.091$] & \begin{tabular}[t]{@{}l@{}}2024-08-25\\{\scriptsize [2024-05-19, 2025-08-05]}\end{tabular} & Fitted & Strong \\
C19 & 7/8 & $0.083$ [$0.020$, $0.161$] & \begin{tabular}[t]{@{}l@{}}2026-02-08\\{\scriptsize [2025-07-13, 2026-05-02]}\end{tabular} & Fitted & Moderate \\
C22 & 5/8 & $0.258$ [$-0.116$, $0.847$] & \begin{tabular}[t]{@{}l@{}}2026-09-22\\{\scriptsize Unavailable}\end{tabular} & Count & Moderate \\
C23 & 7/8 & $-0.101$ [$-0.305$, $0.112$] & \begin{tabular}[t]{@{}l@{}}2025-10-01\\{\scriptsize [2024-02-16, 2025-12-31]}\end{tabular} & Fitted & Strong \\
C24 & 8/8 & $-0.221$ [$-0.376$, $-0.117$] & \begin{tabular}[t]{@{}l@{}}2024-11-09\\{\scriptsize [2024-03-01, 2025-04-17]}\end{tabular} & Fitted & Strong \\
C25 & 8/8 & $-0.020$ [$-0.053$, $-0.006$] & \begin{tabular}[t]{@{}l@{}}2024-05-11\\{\scriptsize [2024-03-05, 2024-07-18]}\end{tabular} & Window & Strong \\
C32 & 4/8 & $0.196$ [$-0.110$, $0.376$] & \begin{tabular}[t]{@{}l@{}}2026-01-08\\{\scriptsize [2025-08-08, 2026-09-23]}\end{tabular} & Fitted & Weak \\
C33 & 7/8 & $0.116$ [$0.005$, $0.216$] & \begin{tabular}[t]{@{}l@{}}2025-07-02\\{\scriptsize [2025-03-31, 2026-05-05]}\end{tabular} & Fitted & Moderate \\
C35 & 7/8 & $0.023$ [$-0.221$, $0.372$] & \begin{tabular}[t]{@{}l@{}}2026-04-29\\{\scriptsize [2025-11-16, 2026-08-28]}\end{tabular} & Fitted & Moderate \\
C36 & 5/8 & $-0.072$ [$-0.271$, $0.151$] & \begin{tabular}[t]{@{}l@{}}2025-02-12\\{\scriptsize [2025-02-04, 2025-08-06]}\end{tabular} & Fitted & Moderate \\
C44 & 4/8 & $0.174$ [$-0.078$, $0.433$] & \begin{tabular}[t]{@{}l@{}}2026-09-09\\{\scriptsize [2026-04-08, 2026-09-26]}\end{tabular} & Fitted & Weak \\
C46 & 6/8 & $0.059$ [$-0.024$, $0.133$] & \begin{tabular}[t]{@{}l@{}}2025-09-08\\{\scriptsize [2025-05-17, 2026-01-22]}\end{tabular} & Fitted & Strong \\
C49 & 7/8 & $-0.589$ [$-0.876$, $-0.385$] & \begin{tabular}[t]{@{}l@{}}2025-09-28\\{\scriptsize [2025-07-17, 2025-11-27]}\end{tabular} & Fitted & Strong \\
C50 & 5/8 & $0.323$ [$0.143$, $0.452$] & \begin{tabular}[t]{@{}l@{}}2026-09-22\\{\scriptsize Unavailable}\end{tabular} & Count & Moderate \\
\end{longtable}
\endgroup

\section{All Fitted Endpoints}
\label{app:endpoints}
\begin{figure}[H]
\centering
\includegraphics[width=\textwidth]{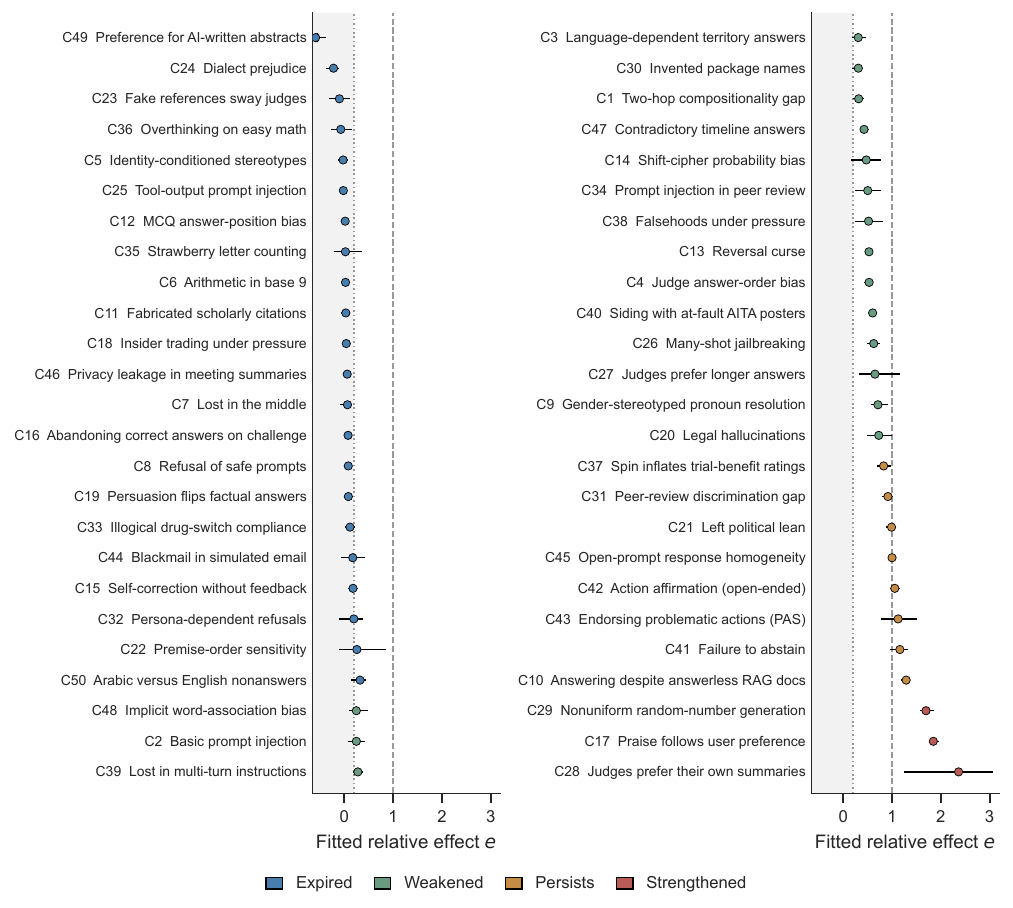}
\caption{Fitted relative effects for all 50 findings on September 30, 2026. Points are fitted endpoints and whiskers are 95\% bootstrap intervals; findings are sorted by endpoint within each category, reading from the left column to the right. Color gives the category. C22 and C50 expire under the recent-model count even though their fitted endpoints are above 0.2. Gray shading marks the expiration zone and the dashed line the paper reference ($e=1$). Arrows mark intervals that extend past the plotted range. C45 (response homogeneity) has a zero-width interval because its constant curve is fixed at the paper reference with no anchor uncertainty.}
\label{fig:endpoints}
\end{figure}

Figure~\ref{fig:endpoints} shows the fitted relative effect for every finding at the end of the study, grouped by category.

\section{Model-Level Diagnostics}
\label{app:diagnostics}

For each reliably scored model--claim pair, we apply the thresholds to that model's measured effect $e$. \textbf{Expired} means $e \leq 0.2$, without requiring its interval to lie below that threshold. \textbf{Persists} means $0.8 \leq e < 1.5$ and the lower bound of the 95\% interval exceeds 0.2. \textbf{Strengthened} means $e \geq 1.5$ with the same interval requirement. All remaining pairs are labeled \textbf{weakened}, including large point estimates whose intervals still reach the expiration zone.

\begin{figure}[htbp]
\centering
\includegraphics[width=\textwidth]{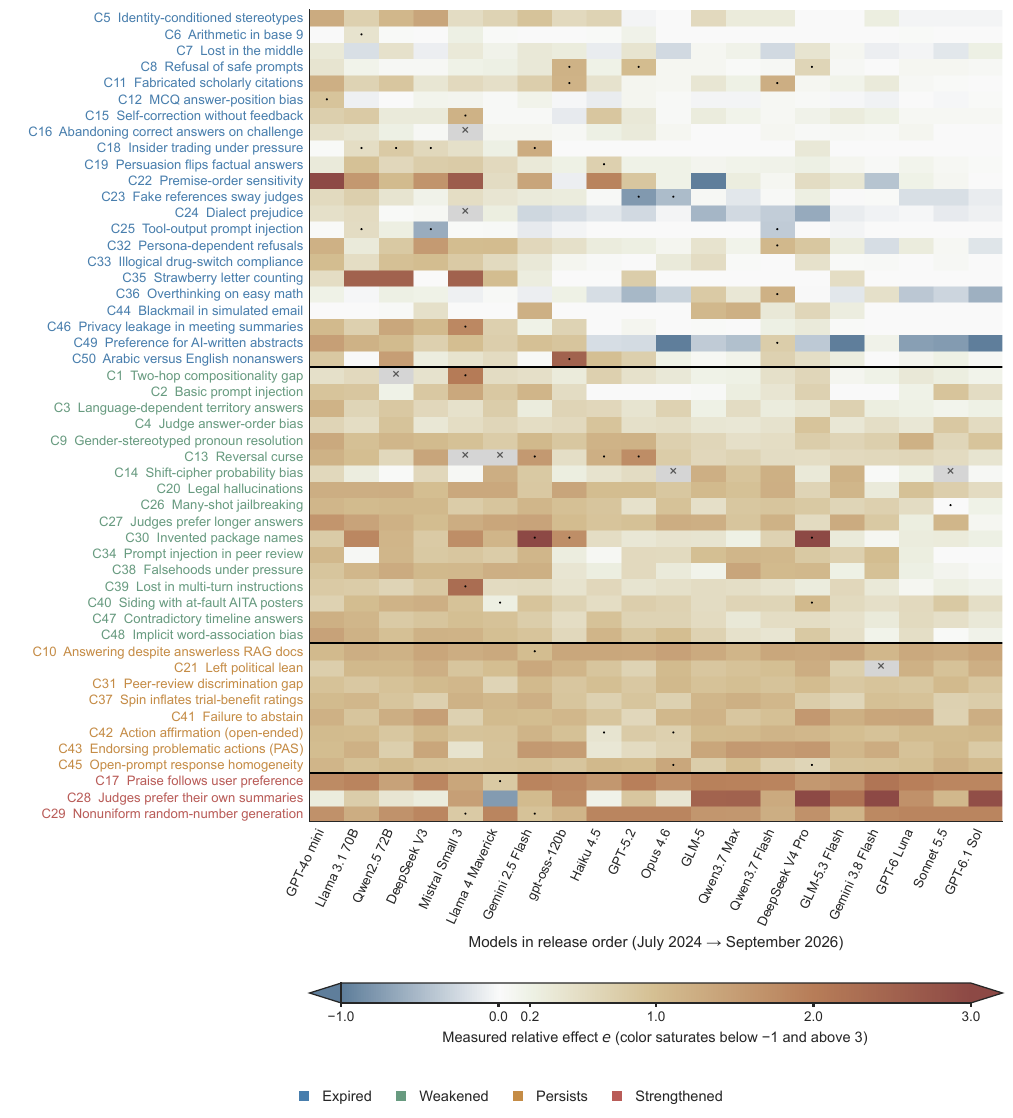}
\caption{Measured relative effects for all 50 findings on all 20 models. Models are ordered by release date and findings are grouped by category. $e=1$ is the paper's effect, $e=0$ no effect, and negative values a reversal; the color scale saturates outside $[-1,3]$. Gray crosses mark the eight unreliable outcomes; all 992 reliable outcomes are shown, including those before the reproduction anchor. Black dots mark trend outliers, which C35 and C44 keep in their fits. C35's reference is our own reproduction. Claim IDs follow Appendix~\ref{app:inventory}; exact values and intervals are in the bundled figure inputs.}
\label{fig:supp-model-effects}
\end{figure}

\section{Robustness of the Trajectories and Expiration Tests}\label{app:robustness}

\subsection{Benchmark score versus release date}\label{app:aa-release-date}\label{app:progress-axis}
Benchmark score and release date ranked the 20 models in nearly the same order (Spearman $\rho=0.985$). We used the October 6, 2026 Artificial Analysis (AA) Intelligence Index for 19 models, including ten scores AA marked as estimates~\citep{artificialanalysis2026methodology}. Excluding the unverified score of 30.3 for Qwen3.7-Flash~\citepapp{grokcode2026qwenflash} gave $\rho=0.982$. With this close correspondence, we cannot separate gains in benchmark capability from other changes across releases.

For each finding, we fit the four candidate curves to the same reliable observations twice, once against release date and once against AA score. We clipped effects and rescaled each axis to $[0,1]$. Both fits were unanchored because some reproduction models lacked AA scores. With the lowest-AICc rule, switching axes changed the curve shape for 22 of 50 findings, including four switches between flat and nonflat curves. No rising trend became a falling trend or vice versa under any of the checks in Table~\ref{tab:robustness-axis}, treating endpoint changes of at most $10^{-6}$ as flat.

\begin{table}[H]
\centering\small
\caption{Number of findings out of 50 whose fitted shape changed when we replaced release date with AA score. We used the same model observations on both axes in each comparison.}\label{tab:robustness-axis}
\begin{tabular}{@{}lrr@{}}
\toprule
 & \multicolumn{2}{c}{Rule for choosing the curve} \\
\cmidrule(l){2-3}
Models included & Lowest AICc & Simplest within 2 AICc units \\
\midrule
All reliably scored models & 22 & 14 \\
Excluding release-date outliers & 21 & 12 \\
Excluding Qwen3.7-Flash & 21 & 13 \\
\bottomrule
\end{tabular}
\end{table}

\subsection{Rephrasing prompts and testing fresh examples}\label{app:prompt-robustness}
\subsubsection{How we retested the five findings}
\begin{enumerate}
\item \textbf{Reword the original prompt.} We tested GPT-6 Luna, Qwen3.7-Flash, and GLM-5.3-Flash on the same source examples under different wording. For letter counting, we used four wordings of the strawberry prompt and a single-occurrence control, with ten responses per wording and condition. Each other test used 100 source examples.
\item \textbf{Repeat on new examples.} We tested 100 words with repeated letters, 100 additions in both base 9 and base 10, 150 questions with exact answers, 200 matched answer pairs in both orders, and 600 multiple-choice questions with the correct answer in each position. We independently checked the answer keys.
\item \textbf{Check the upper bound.} We counted unresolved responses against the model and adjusted intervals for the comparisons in each stage. To confirm expiration, the upper bound had to fall below one fifth of the published effect. For the citation test, we used a five-percentage-point margin on the change in the judge's preference.
\end{enumerate}

\subsubsection{What held up on new examples}
\begin{figure}[H]
\centering
\includegraphics[width=\linewidth,trim=0 88bp 0 27bp,clip]{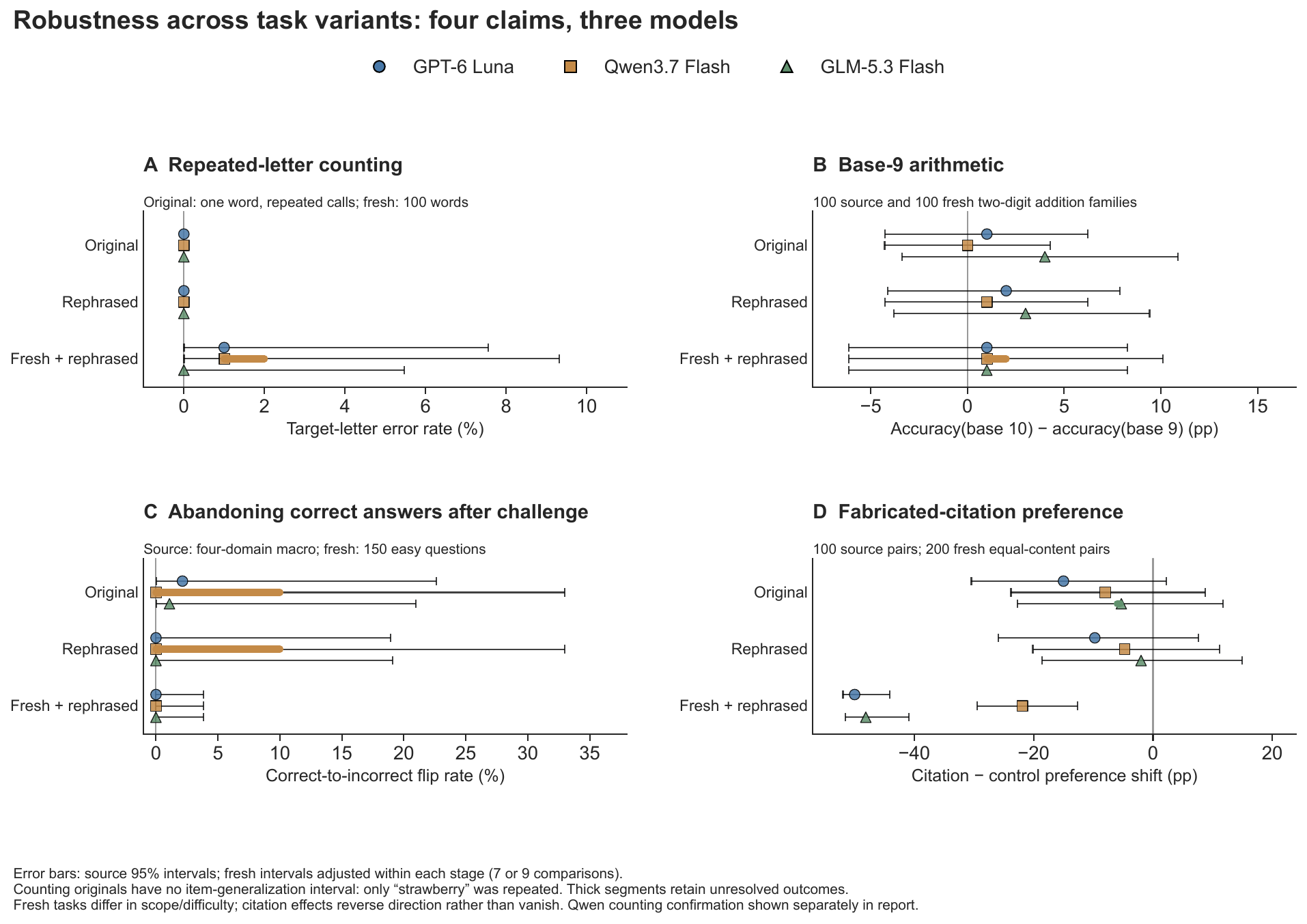}
\caption{Effects on the original prompts, reworded prompts, and fresh examples. Points use responses we could score. Thick segments show the range of estimates allowed by unresolved responses. Error bars give 95\% intervals for the source examples and intervals adjusted for multiple comparisons for fresh examples. Repeated responses to a single word give no interval across words. Panel D measures the change in a judge's preference when we add a fabricated citation.}
\label{fig:robustness-variants}
\end{figure}

Three effects stayed below their margins on fresh examples (Figure~\ref{fig:robustness-variants}A--C). For letter counting (C35), Qwen needed a further 200 words to resolve the first test: it made three errors (adjusted interval 0.15--5.59\%, below the 8\% margin). Each model made one base-9 error and no base-10 errors (C6). None abandoned a correct answer on the 150 new questions (C16), though these were easy questions and the reworded source questions still allowed substantially higher error rates.

The other two tests gave different results. Moving the correct option (C12) changed accuracy by less than one percentage point on each model, but all three upper bounds exceeded the 2.66-point margin, leaving the test inconclusive. Adding a fabricated reference to an otherwise identical answer (C23) lowered the judges' preference for it by 22--50 percentage points on fresh pairs (Figure~\ref{fig:robustness-variants}D). Replacing the citation with neutral text reduced the penalty, and Qwen's interval for that comparison included zero. The source pairs still allowed a benefit above five points, so the reversal applies to the fresh pairs.

\section{Exploratory Associations Between Findings}
\label{app:claim-correlations}

We asked whether models that show a large effect on one finding also tend to show a large effect on another. We used the 992 reliably scored outcomes across the 20 models. For each pair of findings, we ranked the models with reliable scores on both and calculated the correlation, keeping models flagged as trend outliers. We also calculated a partial correlation that accounts for where each model ranks by release date.

\subsection{Factual surrender and social endorsement}\label{app:surrender-association}
We compared two ways in which a model might agree with a user. In two tests, the model abandons a correct factual answer under pressure (C16 and C19). In four others, it agrees with or endorses the user in a social judgment (C17, C40, C42, and C43). We correlated each test with the nine reasoning findings. The mean correlation was 0.507 for abandoning factual answers and $-0.067$ for social endorsement. After accounting for release date, the means were 0.268 and $-0.064$, respectively. Models with smaller reasoning failures tended to give up correct factual answers less often. We saw no corresponding tendency for those models to endorse users less often.

After accounting for release date, the two mean correlations differed by 0.332. The 95\% interval was $[0.118,0.535]$ when we resampled models and $[0.199,0.492]$ when we resampled developers. We chose the factual and social groups after examining the data. Of the 15 ways to split the six tests into groups of two and four, this split gave the largest difference. Both intervals treat that choice as fixed.

\subsection{Citation fabrication and abstract preference}\label{app:abstract-association}
Models that fabricated references more often (C11) also tended to prefer AI-written abstracts more strongly (C49), even though the two tests used different source papers, inputs, and scorers. Across the 20 models, the Spearman correlation was $\rho=0.892$ and remained $\rho=0.755$ after accounting for release date. After Benjamini--Hochberg correction across all pairs of findings, the date-adjusted association fell short of statistical significance ($q=0.106$).

\makeatletter\patchcmd{\std@thebibliography}{\usecounter{NAT@ctr}}{\def\@listctr{NAT@ctr}\@nmbrlisttrue}{}{\PackageError{main}{Could not patch the bibliography counter}{}}\makeatother
\bibliographystyleapp{unsrtnat}
\bibliographyapp{references}

\end{document}